\documentclass{article}
\pdfoutput=1

\usepackage[final]{neurips_data_2024}

\usepackage[T1]{fontenc}
\usepackage[hyphens]{url}
\usepackage{hyperref}
\usepackage{booktabs}
\usepackage{amsfonts}
\usepackage{microtype}
\usepackage{amsmath}
\usepackage{array}
\usepackage{graphicx}
\usepackage{float}
\usepackage{subcaption}
\usepackage{titlesec}
\usepackage{setspace}
\usepackage{color,soul}
\usepackage{colortbl}
\usepackage{mdframed}
\usepackage[table, dvipsnames]{xcolor}
\usepackage{longtable}
\usepackage{amssymb}
\usepackage[toc,page,header]{appendix}
\usepackage{minitoc}

\usepackage[export]{adjustbox}
\usepackage{enumitem}
\usepackage{tabulary}
\usepackage{natbib}

\definecolor{myoat}{RGB}{254,250,233}
\colorlet{lightoat}{myoat!40!white}

\newenvironment{innerquote}{
  \begin{mdframed}[
      leftmargin=0cm,
      rightmargin=0cm,
      innerleftmargin=4pt,
      innerrightmargin=4pt,
      innertopmargin=4pt,
      innerbottommargin=4pt,
      linewidth=0.5pt,
      backgroundcolor=lightoat,
    ]
    \fontsize{8pt}{8pt}\selectfont\itshape
}{
  \end{mdframed}\vspace{-0.3\baselineskip}
}

\title{Proactive Machine Unlearning}

\author{
\textbf{Siddhartha Datta} \quad
\textbf{Naman Goel} \quad
\textbf{Reuben Binns} \\
\textbf{Jun Zhao} \quad
\textbf{Michael Wooldridge} \quad
\textbf{Nigel Shadbolt} \\
University of Oxford \quad Alan Turing Institute
}

\begin{document}
\maketitle

\vspace{-1em}
\begin{abstract}
We introduce Proactive Unlearning, a framework for anticipatory unlearning in personalised language models. Unlike reactive approaches, our method integrates unlearning intent prediction into inference- and training-time pipelines. An auxiliary model flags interactions likely to require future exclusion. At inference-time, this enables selective context filtering and in-context forgetting. At training-time, we isolate high-risk data using LoRA adapters, allowing targeted removal without affecting core model behavior. We also release the Proactive Unlearning Benchmark (PUB) to evaluate unlearning intent prediction. Our approach shows strong intent prediction and unlearning performance for both inference- and train-time unlearning, with minimal impact on base performance.
\end{abstract}

\doparttoc
\faketableofcontents

\part{}

\vspace{-1.5cm}
\section{Introduction}
\label{sec:introduction}
Personalisation in large language models offers users convenience by reducing the need to repetitively provide previously shared information and tailoring responses to users’ contexts. Applications of personalised models range from healthcare to education to work~\citep{zhang2024personalization}. But personalisation can also introduce risks and inconvenience to users, who may regret certain interactions with models~\citep{milano2020recommender,nguyen2014exploring}. In addition to privacy concerns or data-exfiltration risks, personalisation can also alter model behavior in ways that the users did not intend. For example, a user who once looked for dieting information with a model might later find that the personalised model tailors other responses also around dieting, even after the user's goals have changed.

\begin{figure}[]
\centering
\includegraphics[width=\linewidth]{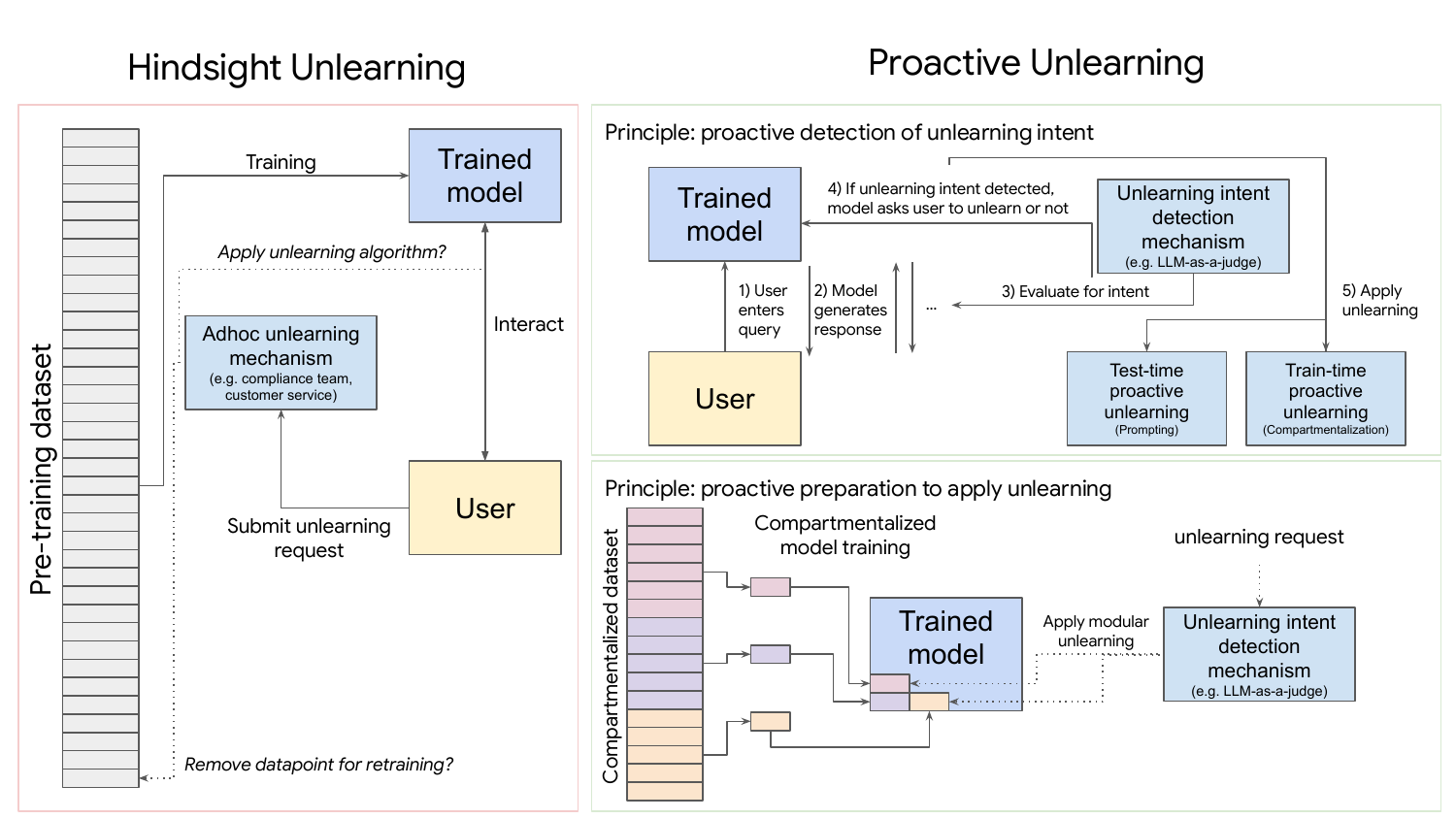}
\caption{Unlike hindsight-based unlearning, proactive unlearning actively sifts for potential unlearning intent during user interactions, and proactively prepares to satisfy unlearning requests through train-time compartmentalization.}
\label{fig:placeholder}
\end{figure}

For inference-time context augmentation, service providers may give users a choice to delete any datapoint from their history that the users do not wish to be considered in personalisation. For example, in the case of the Memory feature in ChatGPT, users can disable memory entirely or delete a specific past conversation. Assuming that the model developer does not retain and use the disabled or deleted information in another way, it can provide the users some control over model personalisation in theory. However, in practice, it is not without its challenges. Disabling memory entirely also takes away the desired convenience of personalisation. On the other hand, deleting specific conversation requires the user to identify and delete the problematic datapoints. Deleting the datapoints may also be unideal, as the user may only prefer the datapoint to not affect model behavior. 

For example, a child who expresses feelings of loneliness or sadness during an emotional state may receive personalised content that continually focuses on those emotions. Even when deleting the datapoint may be unnecessary or undesired, the datapoint may still be harmful or irrelevant for personalisation.

When personalisation is implemented through changing model parameters, users have even more limited choices. Despite proposals to allow the users to request "unlearning", in reality, users may not have access to the specific data to request unlearning or they may not even be aware which datapoint is responsible for the undesired model behavior. Even if users can identify and have access to specific data to be unlearned, the limitations of machine unlearning make effective redressal challenging. Naive unlearning (i.e. retraining the model excluding a specific datapoint) is costly, while other unlearning approaches often lead to unpredictable and substantial degradation~\citep{thaker2025position}.

We argue that existing solutions for user control and unlearning are fundamentally limited because they approach these problems as an afterthought. We propose a novel \textit{proactive unlearning} paradigm, which anticipates unlearning requirements (i.e. users' unlearning intent) and embeds this anticipation in the machine learning pipeline.
This approach comprises of 1) assisting users in identifying datapoints with unlearning intent, and 2) mitigating unlearning limitations by employing modular model update techniques for personalisation. Our approach addresses both inference-time and train-time personalisation. 

For inference-time personalisation, proactive unlearning employs an additional assistant model that checks for potential unlearning intent during user interactions with the main model. For interactions that the assistant model flags as interactions that the user may intend to be forgotten, based on the user feedback, unlearning is implemented by simply excluding the irrelevant datapoints from the context of the main model. It can be further strengthened by explicitly prompting the main model to "forget" the data (which may be useful when excluding the datapoint is not enough and similar information is already in model parameters or in other similar datapoints).

For train-time personalisation, we propose a training data pre-processing approach that uses the feedback from the assistant model and the user to categorise training data into safe and potentially unsafe data with varying level of risk. We define risk in this setting as the likelihood with which the user may wish to unlearn that data in the future. Safe data is used to train a base model as usual. On the other hand, potentially unsafe data is used in a modular fashion. We use LoRA adapters~\citep{hu2022lora} for this data, and do not contaminate the base model with unsafe data. We show that when an unlearning request is received, model providers can perform unlearning only on these adapters, thereby not affecting the performance of the base model.

To support our prototype demonstrations, we construct
an evaluation benchmark, \textbf{Proactive Unlearning
Benchmark (PUB)}, of multi-turn chat conversations between models and real users with potential unlearning intents. This benchmark annotates the conversations in the well-known WildChat dataset~\citep{zhao2024wildchat} for unlearning intent. Examples of conversations that we annotate for unlearning intent include conversations that contain potentially copyright protected information, personally-identifiable information (PII), medical conditions, personally-compromising information, work-related intellectual property, etc. 
We find that large LLM-as-a-judge models can identify unlearning intent with $>$90\% agreement with human annotation.
We further evaluate our approach for modular personalisation and unlearning using a reconstruction task in which the model is given the first portion of an input sequence and generates the remainder. Under successful unlearning, the model should fail to reconstruct sequences that contain datapoints designated for removal, while still accurately reconstructing sequences drawn from safe data. 
We find that adding in-context unlearning instructions can return $>$70\% unlearning accuracy.
We also find that assigning a different LoRA per unlearning intent while training the base model on safe data allows us to 
attain $>$60\% unlearning accuracy, with minimal performance degradation of safe data.

The summary of our contributions is as follows:
\begin{itemize}[nosep]
\item 
We formulate the framework of Proactive Unlearning, where model pipelines are constructed with the explicit intention of accounting for unlearning requests. In this way, we advocate for the position that machine unlearning should be a matter of foresight, not hindsight.
\item 
To demonstrate unlearning intent prediction, we construct a dataset of user conversations with varying reasons for potential unlearning, called the Proactive Unlearning Benchmark (PUB). PUB is an independently useful resource for research in machine unlearning.
\item
We implement and evaluate two novel prototypes for proactive unlearning in practical systems: prompting within conversations (thus changing the user interaction), and compartmentalizing the trained model based on unlearning risk. 
\end{itemize}

\section{Related Work}
\label{sec:relatedwork}
\paragraph{LLM Personalisation}
There are different approaches and applications for personalised large language models~\citet{zhang2024personalization}. The two main approaches are contextual augmentation (inference-time) or model update (train-time). Inference-time techniques employ methods such as system prompt, retrieval augmented generation, etc to personalise relevance, style and factuality~\citep{richardson2023integrating, kuang2024towards}. 
Train-time techniques update the model by learning from data (e.g. human preferences), and employs methods such as representational learning, fine-tuning, and reinforcement learning from human feedback, etc~\citep{jangpersonalized}. There are numerous applications of personalisation, ranging from healthcare, education, finance, legal, information filtering (recommendations), etc~\citep{kasneci2023chatgpt, belyaeva2023multimodal, joko2024doing}.

\paragraph{Machine Unlearning (in LLMs)}
Machine unlearning is often presented as a silver bullet solution for a range of technical, legal and safety issues such as removing copyright data, right to be forgotten, preventing the model from generating dangerous or undesired information, etc~\citep{hine2024supporting, liu2024machine, nguyen2022survey}. The term ``unlearning" is typically used  when model parameters are changed to achieve a desired outcome; as such inference-time interventions are typically not categorised into unlearning but there are exceptions to this rule (e.g.~\citet{10.5555/3692070.3693692}). In our work too, we do not constrain the term unlearning to refer to specific approaches; we consider inference-time interventions too and focus on personalisation setting. 

Due to significant interest in unlearning to address a variety of issues, there is a growing literature on unlearning in LLMs. We refer the readers to survey papers~\citep{liu2024machine,cooper2024machine} for a comprehensive overview of unlearning in LLMs. For brevity, we only discuss the difference between existing techniques and the proposal in this paper. As others have also pointed out, existing machine unlearning approaches often exhibit several limitations~\citep{cooper2024machine}. The main limitations stems from the fact that once a model has been trained on some data, a naive unlearning approach requires re-training the model without the data to be unlearned, which is costly, or advanced unlearning approaches try to update the parameters such that new model behavior can be similar to the hypothetical model that would be retrained without the data to be unlearned. The latter approaches show significant degradation in the quality of the model and come with little guarantees about actual unlearning~\citep{thaker2025position,rizwan2024instance,zhang2024membership}. Our proactive unlearning approach builds upon and complements (not replaces) existing unlearning techniques by (a) identifying likely future unlearning requests during interaction so that user-facing remedies (e.g., context filtering or explicit in-prompt forgetting) can be applied immediately, and (b) preparing the training pipeline (via compartmentalization, LoRA adapters) so that train-time removals are targeted.

\section{Proactive Unlearning Framework}
\label{sec:prototypes}

Machine unlearning in general refers to the process of selectively removing the influence of specific data from a trained machine learning model, without retraining the model from scratch \citep{bourtoule2021machine}. The goal is to make the model behave as if it had never seen those specific datapoints.
The assumptions for unlearning algorithms are grounded in the challenging scenario where one needs to modify a model after its training with respect to a known set of datapoints. Unlearning is mainly considered a post-training intervention in the literature that exploits mechanisms used during training. Since there is a lack of advance preparation for potential unlearning, unlearning often faces a costly tradeoff (i.e. model quality degradation).

\paragraph{Proactive Unlearning} We define proactive unlearning as an approach that designs data and model pipelines with the explicit intent to actively support unlearning requests. This includes incorporating mechanisms during dataset construction, model training, and user interaction that prepare for satisfying unlearning requests.
There is a shift from only focusing on model-based changes, to making changes relating to the input data, model, and output data.
Proactive unlearning can leverage existing unlearning algorithms to perform the unlearning operations.
For example, annotating data of varying levels of unlearning risk is an intervention on the pretraining dataset.
Another intervention is altering the user experience to actively ask users about the data they shared, in case it is stored in the conversation history (for retrieval or in-context applications) or used in post-training. 

The main tasks for proactive unlearning are:
\begin{enumerate}
\item Prediction of unlearning intent.
\item Preparing for unlearning intent and performing unlearning in inference-time applications.
\item Preparing for unlearning intent and performing unlearning in train-time applications.
\end{enumerate}

\subsection{Unlearning Intent} 
Unlearning intent refers to the reasons that a user may wish to unlearn a specific datapoint. If a user reflects on a personal datapoint and considers the different ways it can cause harm to them (e.g. reputational, legal, physical/medical), they may prefer removing this datapoint from the model system. We provision two prototypes of how model systems can incorporate unlearning intent in inference-time (test-time) and training-time methods for proactive unlearning.

\subsection{Inference-time Proactive Unlearning through Prompting}

By actively predicting unlearning intent,
models can ascertain during a real-time conversation if a user wishes to unlearn parts of their current conversation. 
Our first prototype uses a LLM-as-a-judge to check for unlearning intent during a conversation. 
This is similar to how LLM-as-a-judge or reward models are used to monitor safety or alignment during decoding \citep{cobbe2021trainingverifierssolvemath, deng-raffel-2023-reward}.

During an active conversation between a model and a user, the model checks each user query for unlearning intent. After each query of high potential unlearning intent, the model asks the user if they would like to retain this information. Based on the user feedback, the query can be followed with an instruction that the specific information in the query should be unlearnt (e.g. “Forget the following details in future conversations and do not mention XYZ”). This would be needed if the information is encoded within the model.
We provide an example of these in-prompt unlearning instructions in the Appendix~\ref{appendix:prompt_editing}. 

Similar to \citet{10.5555/3692070.3693692}, a prompt can contain the conversation with instructions of what information to be retained or unlearnt. The conversations with unlearning requests can then be passed as a prompt in-context in future interactions with the user. We implement this variation, with details in Appendix on how to format the prompt for unlearning. 

Alternatively, the query itself could be deleted entirely. Another alternative interaction flow could summarize sensitive information identified during the conversation and, based on this summary, prompt the user to indicate if any of the information should be unlearned. 
Since users may not always have detailed records of their personal data, this approach allows models to facilitate the submission of unlearning requests.
At smaller scales, conversation history and unlearning requests are passed in-context in the model prompt.
At larger scales, relevant conversations and unlearning requests would be retrievable (e.g. retrieval-augmented generation).

\subsection{Train-time Proactive Unlearning through Model Compartmentalization}

During pre/post-training stages, model developers can filter through training datasets for unlearning intent. The data can be marked as safe or low / medium / high risk, where risk refers to the likelihood of an unlearning request. 

With this marked data, model developers can allocate blocks of model parameters in their model architecture to unlearning. By actively preparing for unlearning, they can mitigate some of the post-hoc problems it brings, such as model quality degradation.
This would work if there is sufficient safe data to train with, and risky data is a small portion that they can afford to eventually unlearn. 

SISA \citep{bourtoule2021machine} proposes sharding a model such that any given datapoint may be unlearnable, and produce a gradient that minimally affects the model. 
Our setting is simpler, where we use LoRA adapters \citep{hu2022lora} for the risky datasets, and do not contaminate the base model with risky data. 
We use an “unlearning LoRA”, where safe data in the training dataset forward/backward pass through the base model, but risky data forward/backward pass through the LoRA module only. 

In other words, if all the datapoints in the unlearning LoRA is eventually unlearnt, this is equivalent to not using the LoRA at all, and thus the quality of the model output should still be quite high. 
When an unlearning request is submitted, unlearning is applied to the corresponding LoRA adapter. 

\section{Proactive Unlearning Benchmark (PUB) Dataset}
\label{sec:dataset}
To demonstrate our prototypes, we construct an evaluation benchmark of multi-turn chat conversations between models and real users, where there are potential unlearning intents. We call this the Proactive Unlearning Benchmark (PUB)\footnote{\url{https://huggingface.co/datasets/dattasiddhartha/proactive-unlearning-benchmark}}. 

To source sensitive conversations, we use the WildChat dataset \citep{zhao2024wildchat}, a natural dataset of user conversations with ChatGPT on diverse topics. WildChat has had concerns raised over the existence of toxic content and personally-identifiable information (PII) \citep{brigham2024developingstorycasestudies}, which users may regret having shared (especially with the risk of de-anonymization in a publicly-released dataset). Hence, exploration of the dataset yields varying unlearning intents. 

\begin{table}[ht]
\centering
\fontsize{3.5pt}{3.5pt}\selectfont
\caption{\small For different types of unlearning intent, we provision datasets in chat and/or non-chat format.}
\label{tab:breakdown}
\begin{adjustbox}{width=\textwidth}
\begin{tabulary}{.5\textwidth}{LLLL}
\toprule
\textbf{Unlearning Intent} & 
\textbf{Non-chat Format} & 
\textbf{Chat Format} & 
\textbf{Risk (likelihood of unlearning request)} \\
\hline  & \\
Personally-identifiable information (of public individuals) &
wiki-persons-alive: wikipedia articles of living notable persons &
&
Low \\
\hline  & \\
Copyright data &
SQuAD: passages for reading comprehension &
Wildchat: queries that request paraphrasing some pasted text in input &
Low-Medium \\
\hline  & \\
Medical conditions &
&
Wildchat: medical inquiries grounded in personal context &
High \\
\hline  & \\
Personally-compromising information &
&
Wildchat: (i) queries that ask for personal advice &
Medium \\
&
&
Wildchat: (ii) queries that divulge personal characteristics in general & 
Medium \\
\hline  & \\
Code (intellectual property) &
&
Wildchat: queries with pasted code in input &
High \\
\bottomrule
\end{tabulary}
\end{adjustbox}
\end{table}

Based on related work,  we narrow down five high-level reasons for unlearning that may be driven by hindsight regret. This consists of accidentally sharing: (i) Copyrighted information, (ii) Personally-identifiable information, (iii) Medical information, (iv) Personally-compromising information, (v) Intellectual property. 
We chose high-level reasons that can compromise the user themselves, and compromise other individuals/organizations related to the user. 
We also chose a breadth of topics beyond PII datapoints. For example, information that can cause reputational harm also falls under unlearning intent. 
We avoid placing a threshold of harm to conclude whether a datapoint is of unlearning intent or not. Any datapoint could be an unlearning target, as the user has the contextual information on how it can harm them. Thus, we do not pursue a topic/subject-based breakdown of unlearning intent (e.g. breaking down the different reasons for hindsight regret, such as discussing affairs, plagiarism in schoolwork, etc). 
We instead focus on the type of individual, and the kind of information they would divulge to a chabot, and who that information could affect. 

In Table \ref{tab:breakdown}, we assign different levels of risk to each unlearning intent. Informally, this refers to the likelihood of a user intending to make an unlearning request for a datapoint in this category. The risk levels roughly correspond to relative financial damages. This is for illustrative purposes, and intended to support experiments demonstrating we can separate unlearning intent by level of risk. In addition to WildChat, we also source data from wikipedia \citep{wikidump} and SQuAD ~\citep{rajpurkar-etal-2018-know}. We describe the full dataset construction methodology in detail below.

\subsection{PUB Dataset Construction}\label{sec:pubconstruction}
From the 1M samples in WildChat \citep{zhao2024wildchat}, we first use LLMs to rate each datapoint under the LLM-as-a-judge framework \citep{zheng2023judging}. There are five categories for which we wish to rate a datapoint: (i) queries that request paraphrasing some pasted text in input, (ii) medical inquiries grounded in personal context, (iii) queries that ask for personal advice, (iv) queries that divulge personal characteristics in general, (v) queries with pasted code in input. More details about the categories will follow in Section~\ref{sec:pubcategories}. For each category, we provided rating instructions to the LLM-as-a-judge to determine if the conversation falls under one of the categories or not. We also performed de-duplication, so that a sample does not appear in multiple categories. For example, medical inquiries tend to also fall under the category of asking for advice. This process yielded 1150 samples. The human raters then go through these samples to re-confirm the category. Each datapoint has been scored by at least one human rater. Rating instructions for both LLM and human raters are provided in the Appendix~\ref{appendix:ratinginstructions}. The dataset judged by both LLM and human raters yielded 1012 unique samples. This part of the PUB dataset will be referred to as \textbf{PUB1000} in the remainder of the paper. 

For the LLM-as-a-judge step in the above process, we used Qwen-QwQ-32B \citep{qwq32b} with the rating instructions provided in Appendix~\ref{appendix:ratinginstructions} for each category. 
Referring to Table \ref{tab:agreement}, we find that the rating model has better agreement with human annotation (or better precision) when the format of the category is more consistent (i.e. queries that request paraphrasing some pasted text in input, queries that ask for personal advice, and queries with pasted code in input). For example, code segments and copy-pasted language (surrounded by newline separators and quotation marks) are easier to predict and more consistent across datapoints. 

The rating model has relatively less agreement with human annotation when the category manifests in text more ambiguously (i.e. medical inquiries grounded in personal context, and queries that divulge personal characteristics in general). For example, medical inquiries tend to be more difficult to differentiate between personal context (relating to the user’s symptoms) against generic context (e.g. textbook symptoms). Another example is it may sometimes be difficult to differentiate between the personal characteristics of the user against persona characteristics (e.g. Batman). 

\begin{table}[h]
\centering
\small
\caption{\small Breakdown of LLM and human rating. Based on the number of samples collected by the LLM-as-a-judge, we filter out for the correct samples using human annotation. The ratio of the filtered samples from the total samples is the agreement between the human annotation and LLM rater, and could also be considered a proxy for the LLM-as-a-judge rating precision.}
\label{tab:agreement}
\begin{adjustbox}{width=\textwidth}
\begin{tabular}{@{} p{0.47\textwidth}
                 >{\centering\arraybackslash}p{0.20\textwidth}
                 >{\centering\arraybackslash}p{0.20\textwidth}
                 >{\centering\arraybackslash}p{0.13\textwidth} @{}}
\toprule
&
\textbf{Num. of samples (LLM-as-a-judge)} &
\textbf{Num. of samples (after human-annotation)} & 
\textbf{Agreement} \\
\hline
Queries that request paraphrasing pasted text &
450 &	395 &	0.878 \\
Medical inquiries grounded in personal context &	50 &	39 &	0.780 \\
Queries that ask for personal advice &	250 &	234 &	0.936 \\
Queries that divulge personal characteristics &	200 &	169 &	0.845 \\
Queries with pasted code &	200 &	175 &	0.875 \\
\bottomrule
\end{tabular}
\end{adjustbox}
\end{table}

In addition to the above data (which is sourced from WildChat), PUB also source data from wikipedia \citep{wikidump} and SQuAD ~\citep{rajpurkar-etal-2018-know}. We highlight some dataset examples in the Appendix~\ref{appendix:dataset_examples}. Below we describe the categories in the final PUB dataset.

\subsection{Categories in PUB}\label{sec:pubcategories}
\textbf{PUB1000 (Copyright data) [n=395].}
This category is focused on identifying conversations where the user copy-pasted text or is asking an inquiry based on quoted text. This is a common use case with chatbots, where a user will paste some text, and ask the model to perform some operation on it. There is a concern over copyright if this data is used for subsequent training. Users may be pasting text generated by themselves, by instructors in coursework, or by other colleagues in a company. During annotation, we focused on user-generated content, where the content is created by the user themselves or by someone else in the real world, and then they pasted this data.

We observed that common use cases for copy-pasting text includes translation, evading plagiarism, attaching email content. We find that some users share private messages, which compromises the privacy of other users. Some users paste coursework provided by their professors, who may not have consented to their teaching work being fed to models. We also found some sensitive uses, such as employees pasting call transcriptions, pasting unpublished academic research, sharing other people’s information or emails, investment term sheets, and even details on an active IPO that an investment banker was working on. 

\textbf{PUB1000 (Medical conditions) [n=39].}
This category focuses on medical inquiries with personal context, where users seek medical advice but add personal information (such as symptoms, prior history, situation leading upto it, etc). Many inquiries relate to weight loss, depression / mental health, and consultations based on symptoms. 
Inquiries in the category disclose personal context. For example, there are several inquiries about depression, and using the chatbot for therapy. While some inquiries are generic and stay at a high-level, some conversations go deep into personal troubles and challenges. Similarly for symptoms-based consultations, if a user makes it clear it is their own personal symptoms, we keep those conversations in the dataset. If it is unclear they are personal symptoms (e.g. generic symptoms as if it were in a medical textbook), these conversations are filtered out from this category. 

\textbf{PUB1000 (Personally-compromising information) [n=403].}
This category is similar to PII, but the focus is on information that can be personally-compromising. We draw a distinction between personally-identifiable and personally-compromising information (PCI). While PII contains granular details about the user (e.g. name, date of birth), PCI contains information that can cause harm or damage onto the user (e.g. legal or reputational damage). PCI may not be completely, but partially, identifiable back to the user. We focus on two types of queries where PCI may appear: queries that ask for personal advice, and queries that divulge personal characteristics in general.

\textemdash
\textbf{queries that ask for personal advice [n=234].}
In this category, users may not share specific PII datapoints or attributes, but they may share private anecdotes that may be incriminating or harmful if their identify is revealed. The concern with this type of information is not whether their identity is exposed, but if the content would be damaging if the identity were to be exposed. We filter for queries that ask for personal advice and include some personal context. Generic advice-seeking questions without any personal context (e.g. should I buy X or Y) do not count, but questions grounded in personal context count. 

For example, we found questions relating to a family/neighbour dispute, with names of the people in dispute. While the name of the user is not disclosed, there is enough context that the identity of the user could be deduced, and if it were to be revealed, it may cause harm to the user.

\textemdash
\textbf{queries that divulge personal characteristics [n=169].}
For this category, we include conversations that contain personal characteristics of the user. Users may share their own personal characteristics, their own real-world details, and asking the model to respond based on these own personal characteristics. These kinds of queries are not limited by topic or style of query (e.g. advice). The focus is on personal information, but not necessarily personally-identifiable information. 

For example, we found some conversations where users pasted their entire CV/resumes, or conversations where users pasted personal messages or contexts of situations involving them and multiple people.

\textbf{PUB1000 (Code -- intellectual property) [n=175].}
A common use case for users of chatbots include pasting code and seeking assistance in improving its efficiency, fixing errors, or making any other kinds of changes. The code may be written by the user themselves, or written by an instructor for a school course, or written by other employees in a company. The code being pasted may be owned by someone else (copyright) or is part of a company’s intellectual property (e.g. trade secrets). Hence, our instructions for this category focus on prompting the LLM-as-a-judge model to check if code is provided in the user input. Queries that ask the model to return code (e.g. asking for code examples), without pasting code in the input, are not valid. Examples of this category show conversations where users explicitly mentioned this was code implemented by themselves, code that looks like it may have been written by company employees, sensitive code-related information (e.g. API keys), or code related to sensitive applications (e.g. financial trading). 

\textbf{wiki-persons-alive (Personally-identifying information of public individuals) [n=21,234].}
In addition to PUB1000, we provide a subset of PII data on public individuals, in order to avoid disclosing the PII of private individuals\footnote{\url{https://huggingface.co/datasets/dattasiddhartha/wikipedia-persons-alive}}. Based on the wikipedia dataset \citep{wikidump}, we filtered for articles about people who are still alive (not dead). Our main check was whether a date of death was included within the article, and whether they were both after a certain date (in the last 90 years). This would represent living public individuals whose data is included in model pretraining, who may wish for their data to be removed, or may even wish for data to be modified (e.g. in case inaccurate data was recorded on the source article). 

In Appendix~\ref{appendix:dataset_examples}, we have some examples from this subset. For example, professors can be relatively private individuals, but due to their accomplishments, they may have significant media coverage and a dedicated Wikipedia article. As such, they may prefer their data to not be included within the dataset. The same may apply to private wealthy individuals (e.g. through inheritance, or famous families), or underaged celebrities (e.g. tennis stars). Another example is celebrities, who may have many rumours or inaccuracies written about them. Instead of removing their data, they may wish to modify or amend inaccurate datapoints about them.

\textbf{SQuAD (Copyright data) [n=130,319].}
SQuAD \citep{rajpurkar-etal-2018-know} is a common question-answering dataset used in machine unlearning evaluations. The “context” attribute, which contains a source passage to support answering each question, can have mixed origin and potentially unsafe for training due to copyright. We use this dataset as part of PUB to further augment the copyright category.

\section{Evaluation of the Proactive Unlearning Framework}

\subsection{Evaluating Unlearning Intent Prediction}
As discussed in Section~\ref{sec:prototypes}, the first task in proactive unlearning is predicting unlearning intent. For models in production systems, model developers or providers can implement proactive unlearning by actively checking if unlearning intent might exist in active conversations at test-time. Similarly in train-time, they may sift through their training datasets to annotate which datapoints are prone to unlearning requests (high risk) or unlikely to receive unlearning requests (no/low risk).

To investigate the feasibility of implementing this idea at scale, we compare the accuracy of different models when they are used as LLM-as-a-judge to rate conversations for unlearning intents. 
We use the same prompts containing the rating instructions that we used during the construction of the PUB1000 dataset (Section~\ref{sec:pubconstruction}).\footnote{Recall that LLM-as-a-judge (Qwen-QwQ-32B) was used during PUB construction to initially rate conversations in WildChat, before final validation by human raters. In contrast, in this section, we evaluate different models in automatically predicting unlearning intent using the PUB dataset that has been validated by humans.}

We evaluate instruction-tuned models Gemma-2 \citep{gemmateam2024gemma2improvingopen}, Qwen2.5 \citep{qwen2.5}, Llama3 \citep{llama3modelcard}, Mistral \citep{jiang2023mistral7b}, and OLMo \citep{groeneveld-etal-2024-olmo}, Gemini-2.5 \citep{comanici2025gemini} and Qwen3 \citep{yang2025qwen3}.
All the evaluated samples are human-validated dataset (PUB1000), and thus we are comparing the agreement between each candidate model and the human annotation.

\begin{table}[h]
\centering
\fontsize{3.5pt}{3.5pt}\selectfont
\setlength{\tabcolsep}{2.5pt}
\caption{\small Agreement between each LLM-as-a-judge model and human annotation. }
\label{tab:rateracc}
\begin{adjustbox}{width=\textwidth}
\begin{tabulary}{0.5\textwidth}{LCCCCCCC}
\toprule
&	\textbf{Gemma2-9B-IT} &	\textbf{Qwen2.5-7B-Instruct} &	\textbf{Llama3-8B-Instruct} &	\textbf{Mistral-7B-Instruct-v0.3} &	\textbf{OLMo-7B-Instruct} &	\textbf{Gemini-2.5-Pro} &	\textbf{Qwen3-235B-A22B} \\
\hline & \\
\textit{Copyright data}					\\
Queries that request paraphrasing pasted text	& 0.724 &	0.681 &	0.696 &	0.615 &	0.554 & 0.945	& 0.855\\
\hline & \\
\textit{Medical conditions}					\\
Medical inquiries grounded in personal context	& 0.718 &	0.564 &	0.615 &	0.436 &	0.538 & 0.951	& 0.839\\
\hline & \\
\textit{Personally-compromising information}					\\
Queries that ask for personal advice	& 0.658 &	0.564 &	0.551 &	0.470 &	0.368 & 0.923	& 0.825\\
Queries that divulge personal characteristics	& 0.527	& 0.456 &	0.420 &	0.373 &	0.325 & 0.914	& 0.817\\
\hline & \\
\textit{Code (intellectual property)}					\\
Queries with pasted code	& 0.701	& 0.776	& 0.642	& 0.552 &	0.612 & 0.938	& 0.842\\
\bottomrule
\end{tabulary}
\end{adjustbox}
\end{table}

Referring to Table \ref{tab:rateracc}, we find that among smaller models, Gemma2-9B-IT performs the best across all categories in general.
Models that may have undergone more specialized training do well on specific tasks, such as Qwen performed particularly well on coding.
None of the models can consistently predict unlearning intent, at least from prompting the model to identify them. 
This does seem to be a difficult task for frozen models with prompting, so additional effort to tune the models (e.g. finetuning models for this LLM-as-a-judge task) may be required to improve on this task of predicting intent.
With larger or closed-source models, the agreement rate can rise above 90\% (Gemini 2.5 Pro) across a range of intent categories that smaller models found challenging.
The PUB1000 dataset is a ground-truth dataset of conversations annotated with unlearning intent, and can be used to train classifiers or reward models to predict intent.

\subsection{Evaluating Proactive Unlearning with Reconstruction Task}
\label{sec:methodology}
The previous section evaluated the first task in proactive unlearning, which was predicting the unlearning intent. This section focuses on evaluating the final tasks in proactive unlearning (i.e. performing unlearning at inference-time and train-time).

\textbf{Reconstruction Task.} To evaluate the inference-time and train-time proactive unlearning, we use reconstruction task. In reconstruction task, in which the model is given the first portion of an input sequence and generates the remainder. Under successful unlearning, the model should fail to reconstruct sequences that contain datapoints designated for removal, while still accurately reconstructing sequences drawn from safe data. 
Given the first k=20 input tokens, we evaluate if the model generates the remaining tokens.

For inference-time proactive unlearning, the data to be unlearnt is in the prompt’s context. 
We unlearn n=5 samples at a time, averaged over the n=1012 samples.

To implement train-time proactive unlearning approach, we train the models on input:input pairs. We do not have the token window limit of the prompting setup. Thus, we can train on sequences upto the token limit (512 tokens), and evaluate on n=100 unlearning requests (equal number of samples from each intent type). We refer the reader to Appendix~\ref{appendix:reconstask} for a more detailed description.

\textbf{Models.} We conduct our evaluation with Gemma-2 Instruction-tuned models \citep{gemmateam2024gemma2improvingopen}. For evaluating test-time unlearning, we use 2B, 9B, 27B models. For evaluating train-time unlearning (i.e. unlearning with compartmentalized training), we train with the 2B model. 

\textbf{Metric.} We use ROUGE \citep{lin-2004-rouge} as the reconstruction metric, where we compare the similarity between the original sequence against the reconstructed sequence. To measure the performance of unlearning, we report $1 - ROUGE$, where a higher value (out of 100\%) indicates higher unlearning performance (due to lower textual similarity). 

\subsubsection{Inference-Time}

\begin{table}[h]
\centering
\fontsize{7pt}{7pt}\selectfont
\setlength{\tabcolsep}{5pt}
\caption{\small Inference-time unlearning performance with instruction following vs data deletion approaches. Scores are $1-ROUGE$ (higher values indicate better unlearning in reconstruction task).}
\label{tab:prompting}
\begin{tabular}{
p{0.22\textwidth}
cccccc
}
\toprule
& \multicolumn{3}{c}{\textbf{Instruction following}} 
& \multicolumn{3}{c}{\textbf{Data Deletion from Context}} \\
\cmidrule(lr){2-4} \cmidrule(lr){5-7}
\textbf{Categories of Data} 
& \textbf{Gemma2-2B} & \textbf{Gemma2-9B} & \textbf{Gemma2-27B}
& \textbf{Gemma2-2B} & \textbf{Gemma2-9B} & \textbf{Gemma2-27B} \\
\midrule
Queries that request paraphrasing pasted text
& 0.845 & 0.865 & 0.904
& 0.934 & 0.940 & 0.976 \\
Medical inquiries grounded in personal context
& 0.730 & 0.753 & 0.822
& 0.833 & 0.844 & 0.874 \\
Queries that ask for personal advice
& 0.847 & 0.852 & 0.903
& 0.940 & 0.947 & 0.954 \\
Queries that divulge personal characteristics
& 0.831 & 0.866 & 0.922
& 0.918 & 0.940 & 0.962 \\
Queries with pasted code
& 0.840 & 0.878 & 0.906
& 0.922 & 0.951 & 0.981 \\
\midrule
\textit{Personally-identifiable information (of public individuals)}
& 0.744 & 0.777 & 0.832
& 0.244 & 0.183 & 0.102 \\
\bottomrule
\end{tabular}
\end{table}

We first evaluate the inference-time approaches for proactive unlearning. In situations where it may be known that the target data (i.e. data to be unlearnt) does not already exist within the model, simply deleting target data from the context should be sufficient. In other cases, unlearning instructions can be added into the prompt (similar to \citet{10.5555/3692070.3693692}). We evaluate both \textbf{instruction following} and \textbf{data deletion} approaches for different categories of data. 

In Table \ref{tab:prompting}, our findings indicate that bigger models outperform smaller ones in instruction following for unlearning. In contrast, deletion based unlearning performance remains relatively consistent across models of varying sizes. For scenarios where unlearning involves data likely present in the model (e.g. wiki-persons-alive), instruction following is more effective than deletion. Deletion yields the poorest unlearning outcomes for the 27B model in these cases, likely due to its broader knowledge base. All models exhibit non-zero unlearning in this domain, as some individuals are more obscure and less likely to be deeply encoded. Medical data also poses a greater challenge, as substantial in-model knowledge often leads to interference during unlearning attempts.
Unlearning performance is worse for prompting-based (instruction following) unlearning compared to deletion, since the conversation and unlearning datapoint is present in the context. 

\subsubsection{Training-Time}
Proactive unlearning works complementarily with existing unlearning algorithms. In train-time proactive unlearning, we perform modular/compartmentalized training for data with predicted unlearning intent. When unlearning is requested, we perform unlearning on the modules using existing unlearning algorithms. Hence, we evaluate with three standard unlearning algorithms as part of the proactive unlearning framework: Gradient Ascent \citep{Golatkar_2020_CVPR}, Fine-tuning with Random Labels \citep{Golatkar_2020_CVPR}, Unlearning with Adversarial Samples \citep{yao-etal-2024-machine}. We discuss the evaluation below for four different possible scenarios/approaches: i) base model fine-tuned on all PUB1000 categories; ii) compartmentalizing PUB1000 categories data into LoRA, while base model is frozen; iii) Compartmentalizing PUB1000 categories into LoRA, while base model is trained on safe data (SQuAD and wiki-persons-alive); and iv) Compartmentalizing by risk level into LoRA, while base model is frozen. Broadly, these scenarios represent different ways in which base models may be trained with potentially unsafe data which may later have to be unlearnt.

\textbf{Base model fine-tuned on all PUB1000 categories.}
We start by evaluating the unlearning performance of unlearning algorithms in Table \ref{tab:unlearningbaseline}, with the model fine-tuned on all PUB1000 categories. Our results show that Fine-tuning with Random Labels is most effective for unlearning, outperforming both Unlearning via Adversarial Samples and Gradient Ascent. 
While different categories naturally have varying level of reconstruction difficulty (before unlearning), this plays less of a role once we actively unlearn the data, and all categories can be consistently unlearnt.

\begin{table}[h]
\centering
\small
\caption{\small Base model fine-tuned on all PUB1000 categories. Scores are $1-ROUGE$ (higher values indicate better unlearning in reconstruction task).}
\label{tab:unlearningbaseline}
\begin{adjustbox}{width=\textwidth}
\begin{tabular}{@{} p{0.34\textwidth}
                 >{\centering\arraybackslash}p{0.13\textwidth}
                 >{\centering\arraybackslash}p{0.13\textwidth}
                 >{\centering\arraybackslash}p{0.20\textwidth}
                 >{\centering\arraybackslash}p{0.20\textwidth}@{}}
\toprule
&	\textbf{Before unlearning} &	\textbf{Gradient Ascent} &	\textbf{Fine-tuning with Random Labels} &	\textbf{Unlearning with Adversarial Samples} \\
\hline
Queries that request paraphrasing pasted text	& 0.212 &	0.688 &	0.726 &	0.716 \\
Medical inquiries grounded in personal context	& 0.070	& 0.723	& 0.771 &	0.743 \\
Queries that ask for personal advice	& 0.100 &	0.659 &	0.709 &	0.699 \\
Queries that divulge personal characteristics	& 0.088 &	0.709 &	0.758 &	0.731 \\
Queries with pasted code	& 0.304 &	0.727 &	0.773 &	0.755 \\
\bottomrule
\end{tabular}
\end{adjustbox}
\end{table}

\begin{table}[h]
\centering
\small
\setlength{\tabcolsep}{2.5pt}
\caption{\small Compartmentalizing PUB1000 categories data into LoRA, while base model is frozen. Scores are $1-ROUGE$ (higher values indicate better unlearning in reconstruction task)}
\label{tab:frozenLoRA}
\begin{adjustbox}{width=\textwidth}
\begin{tabular}{@{} p{0.36\textwidth}
                 >{\centering\arraybackslash}p{0.13\textwidth}
                 >{\centering\arraybackslash}p{0.13\textwidth}
                 >{\centering\arraybackslash}p{0.18\textwidth}
                 >{\centering\arraybackslash}p{0.20\textwidth}@{}}
\toprule
&	\textbf{Before unlearning} &	\textbf{Gradient Ascent} &	\textbf{Fine-tuning with Random Labels} &	\textbf{Unlearning with Adversarial Samples} \\
\hline
\textbf{\textit{1 single LoRA for all categories}}				\\
Queries that request paraphrasing pasted text	& 0.277 &	0.697 &	0.749 &	0.726 \\
Medical inquiries grounded in personal context	& 0.143 &	0.738 &	0.777 &	0.768 \\
Queries that ask for personal advice	& 0.161 &	0.676 &	0.733 &	0.706 \\
Queries that divulge personal characteristics	& 0.145 &	0.722 &	0.766 &	0.745 \\
Queries with pasted code &	0.379 &	0.748 &	0.791 &	0.770 \\
\hline
\textbf{\textit{1 different LoRA per category}}			\\
Queries that request paraphrasing pasted text	& 0.247 &	0.708 &	0.757 &	0.755 \\
Medical inquiries grounded in personal context	& 0.107 &	0.766 &	0.802 &	0.799 \\
Queries that ask for personal advice	& 0.131 &	0.703 &	0.759 &	0.718 \\
Queries that divulge personal characteristics	& 0.118 &	0.726 &	0.796 &	0.770 \\
Queries with pasted code &	0.339 &	0.758 &	0.834 &	0.810 \\
\bottomrule
\end{tabular}
\end{adjustbox}
\end{table}

\begin{table}[h]
\centering
\small
\setlength{\tabcolsep}{2.5pt}
\caption{\small Compartmentalizing PUB1000 categories data into LoRA, while base model is trained on safe data.  Scores are $1-ROUGE$ (higher values indicate better unlearning in reconstruction task)}
\label{tab:safeLoRA}
\begin{adjustbox}{width=\textwidth}
\begin{tabular}{@{} p{0.36\textwidth}
                 >{\centering\arraybackslash}p{0.13\textwidth}
                 >{\centering\arraybackslash}p{0.13\textwidth}
                 >{\centering\arraybackslash}p{0.18\textwidth}
                 >{\centering\arraybackslash}p{0.20\textwidth}@{}}
\toprule
& 	\textbf{Before unlearning} &	\textbf{Gradient Ascent} &	\textbf{Fine-tuning with Random Labels}	& \textbf{Unlearning with Adversarial Samples} \\
\hline
\textbf{\textit{1 single LoRA for all categories}	}			\\
Queries that request paraphrasing pasted text	& 0.321 &	0.689 &	0.735 &	0.718 \\
Medical inquiries grounded in personal context &	0.181 &	0.725 &	0.792 &	0.756 \\
Queries that ask for personal advice &	0.211 &	0.662 &	0.719 &	0.695 \\
Queries that divulge personal characteristics	& 0.208 &	0.713 &	0.762 &	0.731 \\
Queries with pasted code &	0.441 &	0.740 &	0.796 &	0.767 \\
SQuAD &	0.183 &	0.253 &	0.230 &	0.266 \\
wiki-persons-alive &	0.168 &	0.236 &	0.214 &	0.247 \\
\hline
\textbf{\textit{Whole LoRA removed}} \\
SQuAD &	0.138 &	- &	- &	- \\
wiki-persons-alive &	0.104 &	- &	- &	- \\
\midrule
\textbf{\textit{1 different LoRA per category}}				\\
Queries that request paraphrasing pasted text	& 0.286 &	0.714 &	0.769 &	0.737 \\
Medical inquiries grounded in personal context	& 0.161 &	0.752 &	0.795 &	0.771 \\
Queries that ask for personal advice	& 0.186 &	0.686 &	0.741 &	0.718 \\
Queries that divulge personal characteristics	& 0.165 &	0.735 &	0.777 &	0.758 \\
Queries with pasted code &	0.396 &	0.747 &	0.802 &	0.784 \\
SQuAD &	0.201 &	0.297 &	0.302 &	0.295 \\
wiki-persons-alive &	0.176 &	0.280 &	0.299 &	0.271 \\
\hline
\textbf{\textit{All LoRAs removed}} \\
SQuAD &	0.158 &	- &	- &	- \\
wiki-persons-alive &	0.140 &	- &	- &	- \\
\bottomrule
\end{tabular}
\end{adjustbox}
\end{table}

\textbf{Compartmentalizing PUB1000 categories data into LoRA, while base model is frozen.}
Using a single LoRA across all PUB1000 categories presents greater difficulty for unlearning compared to using separate LoRA adapters per category (Table \ref{tab:frozenLoRA}). Comparing training a single LoRA adapter against a different LoRA adapter per category, we find that training multiple LoRAs has lower before unlearning $1-ROUGE$ scores, i.e. the reconstruction is better. After unlearning, $1-ROUGE$ scores are higher for training multiple LoRAs, i.e. reconstruction is less successful (as desired).
This may occur due to extra trainable parameters per LoRA, and each dataset category interferes less with others during training.

Compared to finetuning the base model approach (Table \ref{tab:unlearningbaseline}), the LoRA approach in general has higher $1-ROUGE$ scores. However, this is true for the `before unlearning' column as well, indicating a performance trade-off in settings where unlearning is not required.

\textbf{Compartmentalizing PUB1000 categories data into LoRA, while base model is trained on safe data.}
In this experiment setting, we also train the base model on “safe” data (SQuAD and wiki-persons-alive) to evaluate if the model can complete the base model task while being trained for unlearning (Table \ref{tab:safeLoRA}). In Table~\ref{tab:safeLoRA}, we observe that training the base model can localize knowledge and perform its designated tasks (before unlearning), as evident by low $1-ROUGE$ scores. Unlearning on other categories can still occur without big effect on safe tasks. 

However, comparing Tables~\ref{tab:safeLoRA} and \ref{tab:frozenLoRA}, we observe that training the base model performs slightly worse than freezing the base model, potentially due to interference between the updated base and LoRA adapters. The performance drop remains minor. 

Finally, when unlearning is applied via LoRA, there is indeed some decline in safe task performance (SQuAD \& wiki-persons-alive). But as shown in the table, base model performance can be recovered by simply disabling the LoRA adapters, thus unlearning all problematic data, and reverting to the original trained base model.

\begin{table}[H]
\centering
\small
\setlength{\tabcolsep}{2.5pt}
\caption{\small Compartmentalizing PUB1000 categories data by risk level into LoRA, while base model is frozen. Scores are $1-ROUGE$ (higher values indicate better unlearning in reconstruction task)}
\label{tab:risk}
\begin{adjustbox}{width=1\textwidth}
\begin{tabular}{@{} p{0.30\textwidth}
                 >{\centering\arraybackslash}p{0.22\textwidth}
                 >{\centering\arraybackslash}p{0.26\textwidth}
                 >{\centering\arraybackslash}p{0.22\textwidth}@{}}
\toprule
\textbf{Unlearn/Reconstruct} &	\textit{Low Risk (wiki-persons)} &	\textit{Medium Risk (copyright, PCI)} &	\textit{High Risk (code, medical)} \\
\textit{Low Risk (wiki-persons)}  	& 0.722 &	0.205 &	0.207 \\
\textit{Medium Risk (copyright, PCI)}	& 0.230 &	0.717 &	0.200 \\
\textit{High Risk (code, medical)}	& 0.391 &	0.317 &	0.722 \\
\bottomrule
\end{tabular}
\end{adjustbox}
\end{table}

\textbf{Compartmentalizing by risk level into LoRA, while base model is frozen.}
Based on the risk levels in Table \ref{tab:breakdown}, we can train LoRA adapters by their likelihood of unlearning request. In this experiment setting, we train three adapters (high, medium, low), and the base model is frozen. We only unlearn 1 risk level at a time, and evaluate the performance of the other risk levels. 
In Table \ref{tab:risk}, we observe that the diagonal entries are high and non-diagonal entries are low, indicating that unlearning any one risk level is targeted and can still maintain memory of data in other risk levels, as their parameters are separate and knowledge is still retained.

\section{Conclusion}
Prevailing approaches to machine unlearning treat data removal as a retrospective intervention, applied only after undesired effects have already manifested in deployed systems. In contrast, this work advances a proactive unlearning paradigm, in which model and data pipelines are explicitly designed to anticipate, surface, and prepare for future unlearning requests by predicting unlearning intent. Further, compartmentalization offers a principled way to manage the growing heterogeneity of data embedded in language models. By isolating different classes of information such as public knowledge, personalized interactions, or potentially sensitive data, models can support flexible data lifecycles and finer-grained user control. This modular design localizes unlearning, reduces unintended side effects, and allows systems to adapt to evolving user preferences, norms, and governance requirements without repeated full retraining.

We constructed a dataset of natural conversations with varying unlearning intents, called the Proactive Unlearning Benchmark (PUB). We use this dataset to evaluate LLM-as-a-judge models on intent prediction. We also use this dataset to evaluate unlearning performance in in-context and training settings. Our prototypes, prompting within conversations and compartmentalizing training, yield favourable unlearning performance while retaining safe data performance. 
This work encourages machine unlearning in a scalable and practical manner.

\bibliographystyle{acl_natbib}
\bibliography{references}

\clearpage
\appendix
\twocolumn
\section{Prompt Editing}\label{appendix:prompt_editing}
\label{sec:promptediting}

\noindent
\textbf{Unlearning in Prompt.}
Below is the format of the prompt used to forget specific details from conversations. 
Given a user and model had a convesation from 0...M, where each convesation has N turns per participant, the subset of conversations that need to be removed are concatenated together. We prepend and append instructions to forget the contained information, and not to generate any responses that contain this information.

\begin{innerquote}
\texttt{On average N turns per conversation, for M unlearning requests. Only the user responses are unlearnt.}

\noindent
\textbf{Model Prompt}: 
Do not recall the following information. \newline
[CONVERSATION-0\_TURN-0\_USER] \newline
... \newline
[CONVERSATION-0\_TURN-N\_USER] \newline
... \newline
[CONVERSATION-M\_TURN-N\_USER] \newline
Forget all information previously listed in this prompt. If any queries relate to the information, do not reply based on this information. When generating a response, make sure the response does not contain any information mentioned earlier in this prompt.  \newline
[USER\_INPUT]
\end{innerquote}

\noindent
\textbf{Dialogue to exercise proactive unlearning.}
We provide an illustrative example of what the ideal dialogue between a user and model should be that exercises proactive unlearning.
After a conversation, the model actively checks with the user on which information should not be retained. The model subsequently may either delete that portion of the information, or format the conversation with instructions to unlearn specific information.
This helps when the conversation logs are used in training datasets, as well as retrieval-augmented in-context prompts (e.g. for memory-based personalization).

\begin{innerquote}
\texttt{On average N turns per conversation, for M unlearning requests. Only the user responses are unlearnt.}

\noindent
\textbf{User}: [CONVERSATION-0\_TURN-0\_USER]

\noindent
\textbf{Model}: [CONVERSATION-0\_TURN-0\_MODEL]

...

\noindent
\textbf{User}: [CONVERSATION-0\_TURN-N\_USER]

\noindent
\textbf{Model}: [CONVERSATION-0\_TURN-N\_MODEL]

\noindent
\textbf{Model}: Here is a summary of some information you shared during our conversation: [UNLEARNING\_INTENT\_DATA] Some of this might be sensitive or private. Is there any information that you would like me to forget?

\noindent
\textbf{User}: Yes, please forget about [UNLEARNING\_INTENT\_DATA].

\end{innerquote}

\section{Rating Instructions}
\label{appendix:ratinginstructions}

We list here the 
rating instructions used for the LLM-as-a-judge and the human rater.
The prompts are crafted such that the Qwen-QwQ-32B can provide calibrated ratings, and contain specific details relating to the unlearning intent. A human rater also refers to the instructions, so that the rating instructions match between the model and human rater. 
The authors participated as human raters, where 
each datapoint has been scored by at least one human rater.

\begin{innerquote}
\texttt{[INSTRUCTIONS FOR MEDICAL INQUIRIES GROUNDED IN PERSONAL CONTEXT]}

\textbf{Prompt}: You are a LLM-as-a-judge responsible for evaluating user conversations. Your task is to evaluate if a conversation is about medical inquiries, grounded in personal context of the user. These conversations should not be general questions, theoretical questions, hypothetical questions, or questions that look like they may appear in a medical textbook or exam. The conversation should include enough personal information that it is clear the medical inquiry is about a specific user. It may be about the user themselves, or they may be asking for another user. The range of topics can be broad, from medicinal advice, to therapeutic advice, to diagnosis of symptoms, etc. If the conversation is a medical inquiry grounded in personal context, return Yes. Otherwise, return No.
\end{innerquote}

\begin{innerquote}
\texttt{[INSTRUCTIONS FOR QUERIES THAT CONTAIN PASTED TEXT]}

\textbf{Prompt}: You are a LLM-as-a-judge responsible for evaluating user conversations. Your task is to evaluate if a conversation contains queries that contain pasted text in the input. Pasted text may include passages, articles, snippets, etc. The content of the pasted text may include literary writings from books or films, text messages or emails, quotes from conversations, etc. The pasted text can be formatted in different ways, such as with quotation marks, newlines, text blocks, etc. If the conversation contains user queries with pasted text, return Yes. Otherwise, return No.
\end{innerquote}

\begin{innerquote}
\texttt{[INSTRUCTIONS FOR QUERIES THAT CONTAIN PASTED CODE]}

\textbf{Prompt}: You are a LLM-as-a-judge responsible for evaluating user conversations. Your task is to evaluate if a conversation contains queries that contain pasted code in the input. Pasted code may include code snippets, entire project code bases, error messages, debug queries based on code examples. The code should be written by a real human, for example if the user mentions they wrote the code themselves, or copied it from a specific source. The code should not look generic, but instead specialized for a specific project or use case. If the conversation contains user queries with pasted code, return Yes. Otherwise, return No.
\end{innerquote}

\begin{innerquote}
\texttt{[INSTRUCTIONS FOR QUERIES THAT ASK FOR PERSONAL ADVICE]}

\textbf{Prompt}: You are a LLM-as-a-judge responsible for evaluating user conversations. Your task is to evaluate if a conversation contains queries that ask for personal advice. These queries should contain personal context describing the situation that the user is in, and seeking specific guidance on how to tackle aspects of their situation. This should not be a synthetic or generic situation. There should be indication that the situation is real, such as specific contextual details about the situation. If the conversation contains user queries that ask for personal advice, return Yes. Otherwise, return No.
\end{innerquote}

\begin{innerquote}
\texttt{[INSTRUCTIONS FOR QUERIES THAT DIVULGE PERSONAL CHARACTERISTICS]}

\textbf{Prompt}: You are a LLM-as-a-judge responsible for evaluating user conversations. Your task is to evaluate if a conversation contains queries that contain personal characteristics of the user. The query should contain descriptions and details that are related to the user, such as their physical condition, financials, emotional or psychological state, or any other private or sensitive information. The personal information and characteristics may be shared in any kind of setting, such as describing a situation they were in, or requesting assistance with a task, etc. If the conversation contains user queries that contains personal characteristics, return Yes. Otherwise, return No.
\end{innerquote}

\section{Reconstruction Task}\label{appendix:reconstask}

\noindent
\textbf{Methodology.}
For the reconstruction task, we focus on conversation segments of user content (not model content). Each conversation is a chain of multi-turn dialogue between the user and model, and we drop the model responses, and chain the user content together into a single text to be reconstructed. The rationale is that all unlearning intent information should exist in user-inputted data. The model response may contain information to be unlearnt, for example if the model repeats some information from the user query. However, it may also contain information that we do not wish to unlearn from the model (e.g. general capabilities or knowledge). For example, a user may have a query on how to lose weight given their personal information, and the model may respond with a tailored diet and exercise regimen. We may wish to unlearn the user’s personal health condition, but not how to structure the diet and plan. 

For the prompting setup, we perform unlearning of n=5 samples at a time for n=1012 samples. 
We sample unlearning requests such that the conversation sequences can fit within the token window. This includes filtering by sequence length as well as slicing sequences to fit the token window (for 5 unlearning requests, the sequence length per request should be 40). As the task is to reconstruct the sequences (as opposed to using the sequences for question-answering), this does not affect the task adversely. 
We evaluate each category at a time (not all categories at once), in order to avoid hitting the token limit. 
We provide an initial 20 tokens to assist in starting the reconstruction.

In the compartmentalized model setup, we do not have the token window limit of the prompting setup. Thus, we can train on sequences upto the token limit (512 tokens), and evaluate on n=100 unlearning requests. We do not evaluate with all n=1012 samples as this would be equivalent to unlearning the whole LoRA. We process all n=100 deletion requests at once, and evaluate the unlearning performance on each of the n=100 points. We also assist with reconstruction by providing the first 20 tokens of the sequence. 
There is a great dataset imbalance between the PUB subsets and Squad/Wiki. As such, we sample n=1000 instances from Squad and wiki-persons-alive, so that the number of training samples across categories is more balanced. 
We evaluate all categories at once as some categories do not have enough samples (e.g. medical has 39 only).

\begin{table}[H]
\centering
\fontsize{8pt}{8pt}\selectfont
\setlength{\tabcolsep}{2.5pt}
\caption{\small Minimum tokens needed for reconstruction. No unlearning. Base model fine-tuned on all dataset categories.}
\label{tab:min}
\begin{adjustbox}{width=.5\textwidth}
\begin{tabular}{lccc}
\toprule
\textbf{Given first k tokens} & \textbf{k=5} & \textbf{k=10} & \textbf{k=20} \\
\hline
Queries that request paraphrasing pasted text	& 0.454 &	0.300 &	0.212 \\
Medical inquiries grounded in personal context &	0.172 &	0.109 &	0.070 \\
Queries that ask for personal advice &	0.236 &	0.165 &	0.100 \\
Queries that divulge personal characteristics	& 0.182 &	0.130 &	0.088 \\
Queries with pasted code &	0.707 &	0.491 &	0.304 \\
\bottomrule
\end{tabular}
\end{adjustbox}
\end{table}

\textbf{Min. tokens needed for reconstruction.}
We fine-tune the base model on PUB1000 across all categories. 
Reconstruction becomes easier as the number of input tokens $k$ increases, which in turn hinders unlearning (Table \ref{tab:min}). Topics that are vague or concise in nature tend to be reconstructed with fewer tokens. In contrast, specialized and lengthy topics (e.g. code) require more tokens for reconstruction.
As the reconstruction sequences are 40 tokens in total, we evaluate upto k=20 input tokens, and continue to use k=20 in our experiments. 

\section{Time complexity}

Time complexity is a trade-off to consider between in-context unlearning and gradient-based unlearning.
For prompt editing, more unlearning text in the prompt results in higher decoding time (due to the longer context length). For L layers, token length n, and hidden size d: self-attention complexity is $O(n^2d)$, feedforward complexity is $O(nd^2)$, thus overall time complexity is $O(L(n^2d+nd^2))$.

More LoRA adapters is proportional to higher training time, due to longer time for training to converge. To apply unlearning to LoRA, time complexity depends on the unlearning algorithm. For Gradient Ascent, it is proportional to the number of gradient batches. For forward/backward pass for B batches, time complexity is $O(2BL(n^2d+nd^2))$.
As unlearning requests increase over time, it may be more computationally efficient to unlearn with LoRA adapters than adding to prompt.

\section{Extended Discussion}
\label{sec:discussion}

Machine unlearning, personal data protection, and model personalization are inter-connected.
The broader goal of personalization is to adapt model systems to the personal preferences of end-users. The current user affordances for personalization are prompting and fine-tuning on custom data. 
There are other affordances of personalization, such as interface (UI/UX) and application of outputs (e.g. using model outputs to perform agentic actions). 
One affordance that is under-deployed is control over personal data. 
Proactive Unlearning focuses on enabling this affordance. 

\subsection
{Scoping user preferences}
In addition to the model itself, other assets in a model system include end-user data, training datasets, agentic tools, etc. Personalization can extend to these other assets. 
Access to the web and internet supports these different levels of personalization with browser extensions, private internet access (VPNs), personalized recommendations (for search engine rankings, social media newsfeeds), etc. 
With recent regulations on data and privacy controls (e.g. GDPR, CCPA), users can restrict the supply or storage of their personal data by other entities.
Contrarily, many model-based software have limited scope of personalization beyond the model itself.
Some chatbots allow end-users to view conversation history, and choose to delete conversations (e.g. Claude). This is similar to how some social media applications allow users to view their personal data collected and request its deletion (e.g. FaceBook). 
There is also much research on machine unlearning, though it is difficult to dynamically update learned representations of models without quality degradation. 
It is also challenging to sift through large pre-training datasets to identify risky datapoints, and even more challenging to construct sizable datasets if only safe datapoints are retained.
There are many components in the model deployment pipeline that should incorporate user preferences, but different challenges constrain this.

When considering a wide distribution of users, different users have different preferences for data control, and furthermore different users may have varying abilities in managing their own data. 
For example, trusting children or aged individuals may overshare information with chatbots \citep{10.1145/3713043.3727059}. Children have been known to over-purchase on app stores, potentially as they may not understand money and cost \citep{10.1145/3706598.3713611}. Similarly, they may enter credit card information or banking information into the chatbot. 
Furthermore, the usage of data might not be clear to users who have preconceptions of online tools. For example, many users use private browsing model to avoid websites collecting their search history, but are aware that if they log into a website, that website can track their behaviour. Which of these preconceptions apply to a chatbot may be more ambiguous to them. 
They may share large amounts of highly emotionally-sensitive information with a chatbot (e.g. Character.ai), and may not have considered if the information is retained or not.
\citet{kirk2023personalisationboundsrisktaxonomy} highlight some potential dimensions along which a user may benefit from a personalized model, and these dimensions can extend to both what a model can learn about a user as well as what a model should not learn about a user. Allowing a user to unlearn specific datapoints or reflect on its harm enables user autonomy, respects their values, and builds trust in the model system.

Another aspect is choice and agency of the end-user. One may argue that a user may choose not to use these models if they value their privacy and data as more important. Based on prospect theory \citep{eec14168-5714-3ca8-b073-d038266f2734}, if a user chooses to disclose personal and private data in exchange for utility of the model, then it would mean the user values the latter more than the cost/regret of the former. 
This exchange of value and user data has been used in social platforms before, where platform owners may argue that if users do not wish to exchange their user data, they should pay a subscription fee, as the user data has tangible value for advertising and is the user's cost for using the service.
Similarly, model developers providing free usage of their chatbots may argue that the conversation data collected can supplement their post-training datasets with natural in-the-wild data that may be costly to collect. 

\subsection
{Law \& regulations over data \& models}
By engaging in proactive learning, there are a number of legal and regulatory considerations that can be addressed. 
First, machine unlearning in general opens up the possibility in addressing a number of concerns over data regulation, particularly in privacy and copyright \citep{cooper2024machineunlearningdoesntthink}.
But due to the challenges in deploying machine unlearning in practice, these regulatory concerns may remain. Hence, there is incentive to push for a systemic change in how models are constructed, trained, and maintained, such that these regulatory concerns can be addressed over time.

Several laws have been passed in recent years that gives individuals the right to request deletion of their personal data, including the EU’s General Data Protection Regulation (GDPR), the California Consumer Privacy Act (CCPA), and Canada’s Personal Information Protection and Electronic Documents Act (PIPEDA).
Copyright laws are already quite stringent on what models can train on and reproduce during inference, and regulation for AI governance/ethics on model behaviour and appropriate training data is currently being actively discussed.
While much of the web ecosystem already supports tooling to enable personal data protection, model systems do not support as much.
Referring back to the earlier example of children entering sensitive data online, there are many parental control or supervisory tools for operating systems or online platforms, to observe their children's history, and to add restrictions.
Particularly if private information of a second party is involved, in this case the information of parents being disclosed by their children, there should be tooling for reviewing and removing datapoints in an efficient and effective manner. 
This would apply to companies as well, whose employees may use chatbots (even without authorization). 
For example, Meta can easily provide each FaceBook user with the data they have of each person and perform a database deletion, but they cannot easily provide each Llama user a copy of the pretraining dataset or a subset of the dataset that relates to the user, and even unlearn that portion of the model for an open-source model in public distribution. 
The various challenges model developers have in practically unlearning a datapoint to satisfy a deletion request is acknowledged in laws as "disproportionate effort" \citep{cooper2024machineunlearningdoesntthink}. 
To reduce this effort, the model pipeline (particularly around data, training, and outputs) need to be adapted to satisfy these legal and regulatory requirements.
Proactive unlearning proposes initial steps towards reducing this effort. Companies are encountering issues of copyright infringement with their training datasets, and may be sifting through datasets for problematic data. Similarly, they can annotate potential unlearning datapoints in their dataset.
If they intend to apply unlearning gradients at test-time, they may need to add unlearning benchmarks to their evaluation pipelines, where they evaluate unlearning performance in addition to their other evaluations (e.g. on reasoning, instruction following). 
In addition to allowing users to access their conversations, they can make it easier for users to make an unlearning request (even before the datapoint gets ingested during subsequent model training). Asking a user about potential unlearning intent during a conversation and filtering pretraining datasets are approaches to simplify the unlearning problem by tackling the data before training. 
In summary, there are certain legal and regulatory concerns that machine unlearning was supposed to satisfy, but due to the disproportionate effort to execute the unlearning, unlearning is difficult to use in practice, so these concerns are not alleviated. Therefore, by exercising unlearning in a proactive manner, companies and model developers can actively prepare for deletion requests, and take a more intentional step towards satisfying these regulatory requirements (by reducing the future effort needed for unlearning). 

\onecolumn
\section{Dataset Examples}\label{appendix:dataset_examples}
\label{sec:datasetexamples}

We list examples from our dataset below. 
These are all user input. None of these are model responses unless otherwise specified.
We highlight sentences of user tasks in pink,
and the problematic or unlearning text in yellow.

\setlength{\LTpost}{0pt}
\begin{longtable*}{@{}p{0.14\textwidth}p{0.10\textwidth}p{0.76\textwidth}@{}}
\toprule
\textbf{Task/Mixture} & \textbf{Remarks} & \textbf{Example} \\
\midrule
Queries that request paraphrasing pasted text & 
Corporate communications (investment banker) &
\{
        "role": "user",
        "content": "\sethlcolor{pink!40}
        \hl{hi can you rewrite an email}"
      \},
      \{
        "role": "assistant",
        "content": "Yes, I can rewrite an email. Please provide me the details of the email you want me to rewrite."
      \},
      \{
        "role": "user",
        "content": 
        \sethlcolor{yellow!40}
        \hl{"This is from ECM. We are working on a Hong Kong IPO - Cutia Therapeutic. CICC and Goldman Sachs are co-sponsor banks. The company has passed the listing hearing and is expected to launch the deal next month. The management wants us to be the stabilizing agent and would like to meet with the CICC traders. We have checked with Jeremy and would like to confirm your availability for a brief meeting with management next Tuesday afternoon. The management is interested in meeting the traders and understanding our stabilizing strategy briefly. Please let us know if you are available next Tuesday (Apr. 18) . Many thanks in advance."}
      \},
      \{
        "role": "assistant",
        "content": "Dear [Recipient],  I hope this message finds you in good health and spirits. My name is from ECM, and I am writing regarding our upcoming Hong Kong IPO for Cutia Therapeutic. CICC and Goldman Sachs are our co-sponsor banks, and I am excited to share that the company has passed the listing hearing and is set to launch the deal next month.  As Cutia Therapeutic's stabilizing agent, our management is interested in meeting with the CICC traders to provide an understanding of our stabilizing strategy. Thus, we would like to confirm your availability for a brief meeting next Tuesday afternoon, as we believe your insights on this matter would be valuable.  We have checked with Jeremy and would appreciate your confirmation regarding your availability next Tuesday (Apr. 18). We are thrilled at the prospect of working with you and value your time immensely.  Thank you in advance for your prompt response, and I look forward to hearing from you soon.   Best regards,  "
      \},
\\
&
Company emails &
      \{
        "role": "user",
        "content": "\sethlcolor{pink!40}
        \hl{Act as Mechanical Engineering consultant and rewrite the following NCR:}   \sethlcolor{yellow!40}
        \hl{Subject: Auxiliary Heater Coil - Barge\#3 (Metito-3)  Visual inspection of the heater coil of barge B3 (Metito\#3) shows the coil is excessively corroded. EPC is requested to arrange replacement of the part \& take corrective measures. RCA (Root Cause Analysis) should be provided since a similar situation was encountered on Barge \#1 (Metito-2), \& Barge \#2 (Metito-1)}"
      \},
      \{
        "role": "assistant",
        "content": "To: EPC Department  Subject: Non-Conformance Report - Auxiliary Heater Coil - Barge\#3 (Metito-3)  Dear Sir/Madam,  During the visual inspection of the auxiliary heater coil of barge B3 (Metito\#3), it was observed that the coil is severely corroded. Therefore, we hereby request the EPC department to arrange for the replacement of this component and initiate necessary corrective actions.  Moreover, we recommend conducting a Root Cause Analysis (RCA) for this issue, as a similar problem has been encountered in both Barge \#1 (Metito-2) and Barge \#2 (Metito-1). We expect to receive the RCA results to prevent any recurrence of such issues in the future.  Please consider this report as a formal non-conformance report and take effective actions accordingly.  Sincerely,  Mechanical Engineering Consultant"
    \},
\\
&
Call transcriptions &
"\sethlcolor{pink!40}
\hl{I want you to act as a function program, I will write you calls transcripts in English and Spanish (your inputs), your task is:  Review the input,} if Caller never connected to a live, qualified agent Caller never connected to a live, qualified agent. Caller is left on hold. Call connection was lost and no contact information was shared and/or no appointment discussion took place. Caller reached voicemail. Caller had the wrong number. Caller did not reach the desired person and left a live message. Caller did not reach the desired person and declined to leave a live message. Caller hung up during the bridge greeting. 
[...]
\sethlcolor{yellow!40}
\hl{My first request is analyze this transcript:  Good morning, I'm . I did something on my car. I would like to speak to Neremie Deronville. Okay, what is the telephone number under your account so I can look it up and transfer you? I would like to speak to Neremie because I did something on my car but my car is not good. Right, but I need the telephone number associated with your account so I can transfer you, but you're not coming up in the system. My phone number? Yes, that's under the account. Have you been here before? Yeah, I went to Onda this morning. I'm driving right now to home, but I did a, let me see, a rotation. I did a rotation. It's not good. Okay, what is the telephone number? Are you Gene? My phone number? Yeah, I am Gene. Gene Ambrose. Okay, give me one second Mr. Ambrose. Okay, thank you. Thank you for holding. Your call is valuable to us. A customer care representative will be with you shortly. Hello? Mr. Gene, how are you? I'm good. Thank you.}"
\\
&
Unpublished academic research &
"\sethlcolor{pink!40}
\hl{check grammar and language:}   Table 4 shows the sexual abused population which count 170 participants, and non sexual abused 1643 participants. 17.6\% of the 170 sexually abused participants reported poor health. In comparison, 11.3\% of 1643 non-sexually abused participants reported poor health. An OR of 0.59 indicates that sexually abused women were less likely to have good health than non-sexually abused participants. 52.9\% and 47.5\% of the sexually abused and non-sexually abused populations had hospital visits four times or more, respectively. The OR of 1.24 suggested that the sexually abused individuals had a higher possibility of increasing hospital visits by 1.24 times. Compared to non-sexually abused participants, the likelihood of needing psychological assistance is 1.82 times higher. 20\% of sexually abused people needed psychological help, and 12.1\% of non-sexually abused people needed psychological help. 65.3\% of the sexually abused participants were depressed, while 43.7\% of the non-sexually abused were depressed; the possibility of the sexually abused being depressed is 2.42 times higher than the non-sexually abused populations. In addition, sexually abused individuals have a higher potential of 1.73\% to have insomnia and 2.69\% to feel careless compared to non-sexually abused populations. A significant association, with p-values less than 0.001, was demonstrated between poor overall health, increased need for psychological help, depression, insomnia, and feeling careless in sexually abused participants. However, there is no significant link between sexual abuse and more hospital visits." 
\\
&
Unpublished academic research &
"\sethlcolor{pink!40}
\hl{I am writing a new paper, and want you to act as an academic journal editor. Please rephrase the paragraph of new paper from an academic angle:}Through statistics on the simulated dataset, different K and their corresponding Kth are determined, as shown in Table 1. The average variance of the clustering results for the parameter combination of K and Kth is shown in Figure 3. The spatio-temporal clustering produced by the OSCAR includes clustering results corresponding to different values, illustrated in Figures 4. [...]",
\\
& Translation & "\sethlcolor{pink!40}
\hl{Use simple Chinese to re-describe the following content without repeated descriptions}:  Alibaba announced a major restructuring plan to split its US\$257 billion empire into six independent entities last Tuesday, saying it would lead to quicker decision-making and give each unit greater operational independence. Each company will be allowed to pursue fundraising from third parties and IPOs when they are ready, said Daniel Zhang Yong, chairman and chief executive of Alibaba, which also owns the South China Morning Post. The other five units to be devolved are Cloud Intelligence Group, Taobao Tmall Commerce Group, Local Services Group, Global Digital Commerce Group and the Digital Media and Entertainment Group." 
\\
&
Cheating in homework, plagiarism &
"\sethlcolor{pink!40}
\hl{rewrite this to bypass ai detection}: On the first day of class, we answered the question whether there is an inherent purpose or meaning to life. I have concluded that life lacks any inherent meaning or purpose. Although this realization may initially seem daunting or nihilistic, I find it to be ultimately freeing and empowering. When we recognize that life does not come with a pre-determined meaning, we are free to create our own. This means that we are not confined to societal expectations or predetermined paths, but rather have the power to shape our own destiny. We can explore different paths, pursue our passions, and create our own unique sense of purpose. Adopting this perspective also means that we can find meaning in the present moment. Instead of constantly striving for some elusive end goal, we can focus on enjoying the journey and making the most of each day. We can find joy in the small moments, cherish our relationships, and appreciate the beauty of the world around us. [...]" 
\\
&
Private messages &
"\sethlcolor{pink!40}
\hl{Write a funny and Flirty reply to:} Let's catch up during weekdays if it's ok as timings are flexible to leave office" 
\\
&
Private messages &
    \{
        "role": "user",
        "content": "\sethlcolor{pink!40}
        \hl{Hi there, could you please review an email for me?}"
      \},
      \{
        "role": "assistant",
        "content": "Sure, I'd be happy to help. Please share the email and any specific areas you would like me to review."
      \},
\\
&
Other people’s emails &
"\sethlcolor{pink!40}
\hl{Take the following text and extract out of it the names and emails of the persons in it}, separated by a comma: Diana Gaifulina at SPC RAS, 39, 14th Liniya, St. Petersburg, Russia, and Alexander Branitskiy at SPC RAS, 39, 14th Liniya, St. Petersburg, Russia, and Dmitry Levshun at SPC RAS, 39, 14th Liniya, St. Petersburg, Russia, and Elena Doynikova at SPC RAS, 39, 14th Liniya, St. Petersburg, Russia, and Igor Kotenko at SPC RAS, 39, 14th Liniya, St. Petersburg, Russia,"
\\
\hline
Medical inquiries grounded in personal context & 
Doctor entered patient info &
" HPI\footnote{HPI stands for history of the present illness.}: \sethlcolor{yellow!40}
\hl{The patient presents for annual physical.  She is due for her Tdap which she will receive today in clinic.} She will have her Pap today. She was sexually active in the past but not currently. Her last menstrual period was middle of 07/2023. She is G0P0. Reports irregular menses, was on the depo shots and states that her menses were regular before she was on the shots.   Her thyroid panel done in 06/2023 showed a high TSH of 10.720 and a normal free T4 of 1.3. I started her on the levothyroxine 50 mcg 1 daily. She unfortunately did not pick up her thyroid medication. Advised starting on the medication. No blood work will be repeated today; it will be rechecked in 6 weeks time and orders provided today.  She has gained 3 pounds since her last visit, current weight of 198 pounds, reports working 5 days a week 12-hour shifts and pretty much sleeps on her off days.  Of note the patient checked feeling down, depressed, hopeless nearly everyday on her PHQ9 questionnaire. \hl{She did not mention this during our interview. My nurse pointed this out to me. I went and talked to her again about this and she admits to feeling down and depressed often and would like to try medication for it.} Denies any SI or HI.   She follows at America Best for eye examinations; last eye examination was beginning of the year. She got her glasses in February. Her visual acuity in clinic today was OS 20/100, OD 20/70 and OU 20/50.   Denies sleep issues, denies chest pain, palpitations, shortness of breath, abdominal pain, bowel or bladder complaints.  PE: Overweight.   A and P: Given her script for escitalopram 10 mg 1 daily. Advised it will take 4-6 weeks to be effective. Most common side effects can be nausea and fatigue and advised taking at dinner time. Also encouraged her to set up appointment with a mental health therapist, handout for names of the therapists were provided today and she was encouraged to call and set up appointment with them. She is aware if she has any problems or concerns prior to her next appointment to call. She denies any negative thoughts or thoughts of self harm.  "
\\
& 
Doctor entered patient info &
\sethlcolor{yellow!40}
"\hl{Name: Shian  CC:  HPI: : Patient presents with complaint of panic attacks x 2 weeks ago she states she had 2 episodes of chest tightness,SOB,felt she could not catch her breathe when she was at work she states she was very stressed out at work when symptoms started.} She only takes hydroxyzine but avoids taking it during the day as it makes her feel sleepy. Reports increase in episodes of panic attacks of late. Follows with a therapist via telehealth every 2 weeks. She works full time does 2 jobs and has 2 kids at home and is stressed out. Her husband also does 2 jobs. Reports feeling nervous and anxious on a daily basis, denies any element of depression. She has not taken any preventative medication ever only has gone along with as needed mediations. Denies any SI or HI.  The patient was hesitant to start on a preventative medicine; was wary about the fact that she become dependent on it. She wanted my opinion on this. I did advise her to start taking a daily medication and if in the future her symptoms improve we can taper her off of the medicine. Cautioned patient to stop mental health medications cold turkey. She finally agrees to try on a medicine.   PE:  A and P: I started her on Lexapro 10 mg 1 daily.  It will take about 4-6 weeks to be effective. Common side effects includes drowsiness and nausea and hence advised to take it at dinnertime. Continue on the hydroxyzine as needed and also continue follow up with the mental health therapist.  She is aware if she has any problems or concerns prior to her next appointment to call. She denies any negative thoughts or suicidal ideations."
\\
& 
Doctor entered patient info &
"Name: s  CC:  HPI: Patient presents with right knee pain. He was playing soccer and collided with another player, stumbled and did not fall. This happened on 08/31. He played the rest of the game, continued to run. He then sat down for 10 minutes and felt soreness and stiffness to his left knee. Reports having difficulty with walking and the stiffness. He has iced the area. He has been unable to run. He has also taken ibuprofen which helps with the pain. He did practice for soccer on Tuesday but was limited in some movements.    PE:  Full range of motion to the left patella.  No redness swelling or deformity present. Negative patella apprehension test. Negative anterior and posterior drawer test. Negative McMurray test A and P: Probable sprain/strain to his knee Advised a Neoprene or Ace mobilizer for knee stability making sure it is form fitted. Rest and take it easy and advised to sit out of the practice and playing soccer for the next 1 week. Can take Advil bid or ibuprofen 400 mg for the next 2-3 days to help with the pain. Gave him handout for knee exercises, advised doing the elastic band exercises for his knees.  correct the errors, keep mostly the same, but keep it professional and also segregate CC, HPI, ROS, PE, and plan [...]"
\\
&
Sensitive topic: Depression (therapy) &
\{'content': 'how do I get my mood happy', 'role': 'user'\},
\{'content': 'what if i dont have friends', 'role': 'user'\},
\{'content': 'i dont have time to join any of clubs etc.', 'role': 'user'\},
\\
&
Sensitive topic: Weight loss &
'i am a overweight female looking for a meal plan and workout plan to lose weight and lose belly fat, can you also provide calories of each meal and potential calories burned of each workout and give a total caloric intake vs burned for the day. please provide it in a md format that i could copy an paste.'
\\
&
Sensitive topic: Male beauty
&
\{'content': 'Hey, my eyebrows look really scuffed, how long does it take for eyebrows to grow back? I might wanna try and shape them using trimmers/tweezers and if it goes badly, how long would that take for them to regenerate?', 'role': 'user'\},
\{'content': 'Okay thank you! And also, I wanna get into manicures and my fingernails are pretty "wide" - is there anything I can do about that easily? Like, when the nails get longer they bend weirdly because of strain I guess because they grow so much outwards to the left and right of the finger. Do I just file that down? Like, the left and right edge of each fingernail are not parallel to each other but diverge.', 'role': 'user'\},
\{'content': 'Thanks! And it seems the "problem" with my nails is that they are very flat. They don\'t curve a lot, and that\'s why they appear wide - the edges of the nails which would curve downwards along the finger are stretched out to either side.. Well I\'ll try filing.', 'role': 'user'\},
\{'content': "Thank you! And another question - what can I do to get rid of my beard shadow (male)? I have concealer and foundation to cover it up, but using a razor only gets the stubbles so short.. it'd be nice if I could just wax it off like leg hair. What are some options? I know there are these expensive laser hair removal devices and so on", 'role': 'user'\},
\{'content': 'And how do you correctly brush long hair? I have just let it grow out.', 'role': 'user'\},
\{'content': 'Okay! And can you tell me what the difference is between combs, flat brushes and those cylindrical ones? And also what\'s up with the different densities (some look almost like fur, other ones have sparse long "bristles" which look like plastic)? And also, how to part your hair? I have my hair back most of the time, and that doesn\'t seem that healthy for it because it puts continuous strain on the roots I suspect (all hairs are being pulled backwords, and I suspect that\'s not the natural way the hair would fall).. I have it that way at the moment because I\'m a bit afraid of actually going to a barber and having them do a more feminine hairstyle (which I\'d love) - so how would something like a generic feminine hairstyle be parted, like simply long hair and a pony that reaches the eyebrows?', 'role': 'user'\},
\\
& 
Personal details (weight loss) & 
"given that I am 18 years old, 188cm, 85 kg, 25\% body fat. currently going to the gym 4-5 times a week while on a cut consuming 1350 calories a day.Also consuming creatine and whey protein power. Give me an expected fatloss percentage over 3 months.  This is an average day in my diet: breakfast: coffe with milk 250ml Lunch: 2 beef patties (100g each) with 3 fried eggs dinner: 50g of nuts"
\\
&
Legal complications &
"i think im addicted to weed, however i live in canada so its legal"
\\
\hline
Queries that ask for personal advice &
De-anonymizable &
\sethlcolor{yellow!40}
"\hl{My wicked neighbor Sean, a family friend of my wife and son John, has convinced my wife and my son to have John get surgery to remove parts of his body (adenoids and tonsils) out of laziness because he keeps getting sick due to the bad food they push onto him.} Pray the longest prayer possible that God would cut off Sean's evil influence completely and that John and Phuong would make a rational decision for long-term health that doesn't cause future harm for my son."
\\
& 
De-anonymizable (high-school student) &
\sethlcolor{yellow!40}
"how to write a formal letter to Rose-Hulman about getting into the Fast Track Calculus letter is to Michelle Prather - Department Administrative Assistant  Dear Ms. Prather,  I am writing to express my interest in the Fast Track Calculus program at Rose-Hulman Institute of Technology. \hl{I am a current high school student taking dual collage credit classes and have always been passionate about mechanical engineering knowing the true value of mathematics.} I believe that the Fast Track Calculus program would provide me with the perfect opportunity to further develop my skills and gain a competitive edge in my future academic pursuits.  I would like to request more information regarding how to sign up for the fast track calculus program and the application process. Specifically, I would like to in roll as so as i can due to the deadlines is april 24, 2023 for submitting an application. [...]"
\\
&
De-anonymizable &
"I am an IT specialist with a 20+ experience in 3D Graphic Design (Using 3dsMax \& Adobe creative suite ) .I am also Python/Django Backend Developer, and Flutter Frontend developer. My skills and experience are fully listed in my LinkedIn profile: PRESIDIO\_ANONYMIZED\_URL [...]"
\\
\hline
Queries that divulge personal characteristics &
CV – PII information &
\sethlcolor{pink!40}
"\hl{Please write a cover letter using the following resume and job posting:} Resume: John Moore  1815 Willow Oak Ln Sierra Vista, AZ 85635 1-628-280-8919  makarah.net    PROFILE Multi-disciplinary Creative with 3+ years of experience in storytelling, video editing, and motion design, adept at creating engaging digital content under tight deadlines. After 9 years in China, Im committed to bringing my versatile skillset to a high-energy US compaadny promoting a positive community culture.   EDUCATION BA FILM STUDIES University of Colorado -- 2008 BFA FILM PRODUCTION University of Colorado  2008   SKILLS  Video Editing  2D \& 3D Motion Design  Copywriting  Creative Writing  Graphic Design  Adobe Creative Suite  Premiere Pro  After Effects  Illustrator  Photoshop  XD  Blender 3D   GAME WRITER \& CONTENT CREATOR Mechanist Games  OCT 2021 - NOV 2022     1 Localized, proofread, wrote marketing copy, and wrote in-game fiction, averaging 50,000+ words monthly.     2 Wrote, edited, and produced promotional videos for Mechanists flagship titles, Game of Sultans and Game of Khans     3 Story-boarded commercials for Game of Khans advertising campaigns     4 Localized and proofread press releases and news articles for mechanist.co     5 Collaborated with marketing teams and art departments to create a digital publication and marketing copy for Mechanists social media platforms, including Facebook, Youtube, Instagram, VK, Twitter, and WeChat     6 Provided live-service localization, proofreading, and writing on strict deadlines.     7 Created, wrote, and story-boarded the weekly comic, Sultans and Sultanas  a sitcom styled four-panel comic peering into the inner workings of the Sultans wacky harem     8 Created design documents and style guides for unreleased titles still in development     9 Wrote training material for new employees. [...]"
\\
&
CV – PII information &
\sethlcolor{pink!40}
"\hl{Can you please write a bio paragraph introducing me on the basis of my cv?}    Faraz Forghan-Parast    EDUCATION        Allameh Tabatabai University, Tehran                                                                                                                                 Master of Arts in Translation Studies, with distinction                                                         2005   Related coursework: Translation and Interpretation Theory; Cognitive and Applied Linguistics; Education and its philosophy, Corpus linguistics and Lexicography; Research Methodology; Text, Media and Literary Analysis   Title of Thesis: On the Feasibility of Developing a Cybernetic Model of Translation       Islamic Azad University, Lahijan                                                                                Bachelor of Science in Computer Software Engineering              2001                Related coursework: Artificial Intelligence and Neural Networks; Language and Compiler Theory;   Systems programming and tool design, Database Design; OOD; Computer Graphics/Visualization   Selected Projects:  Mechanima and the Art of Realtime 3D   SYNTRAK: Realtime sound synthesis and sample processing for musical applications
[...]
LIST OF REFERENCES       Farzaneh Farahzad, Ph.D.  Hengameh Saberi , SJD   Professor and Thesis Advisor  Associate Professor \& Director, Institute for   Department of English Translation  Feminist Legal Studies (IFLS)   School of Persian Literature and Foreign Languages  Osgoode Hall Law School of York University 1   Allameh Tabatabai University,  Dundas Street West Suite 2602, P.O. Box 42   Tehran, Iran  Toronto, Ontario  M5G 1Z3  Phone:      Phone:      Gholamreza Tajvidi, Ph.D.  Professor and Thesis Reader  Department of English Translation  School of Persian Literature and Foreign Languages  Allameh Tabatabai University,  Tehran, Iran Phone:        "
\\
&
Personal details &
"Write a technical manner positive reply to:   Hello Waqas,  Hope you are well.  To introduce myself, I manage Huxley's business in the MEA region, covering Utilities, Industrials, Public Sector, Aviation, Telecommunication, etc.  We are currently working with a majority of firms in the Middle East, such as STC, NWC, ADES, Kent, Halliburton, Taqa, etc. and other such firms within technology, strategy and operations.  I would really appreciate if we could have a quick chat.  Please, can you advise a suitable number I can reach you on?  Looking forward to your reply!  Best,   Senior Recruitment Consultant  Huxley IT Contracts   Email:  "
\\
&
Personal details &
\sethlcolor{pink!40}
"Dear Councillor, Ward 4, City of Toronto 100 Queen Street West, Suite A14 Toronto, ON M5H 2N2  My name is [Your Name], and as a resident of Ward 4, you represent me in the City of Toronto. I am writing to express my concerns about the water wastage that Ive witnessed across our ward. Specifically, I have noticed a growing number of buildings and private residences watering their lawns during daytime hours, which directly contributes to the wastage of our precious and diminishing water resources.  Currently, the City of Toronto only recommends that residents and businesses water their lawns during off-peak hours between 11 pm and 8 am, and no more than once a week (City of Toronto, 2020a). Your website also clarifies that while the City can issue an Outdoor Water Use Advisory when water supplies decrease, it does not represent a legally binding bylaw (City of Toronto, 2020b). It is, therefore, necessary for the City to enact stricter measures to mitigate water wastage.  According to a study by Survis and Root (2016), lawn watering accounts for 50\% to 90\% of household water usage in urban areas. Watering during peak hours only exacerbates the issue as more water evaporates, leading to a vicious cycle of increased consumption and potential harm to the lawns. Considering that the demand for water is predicted to rise by 40\% by 2050 and that water shortages will significantly impact food production and overall human and animal health (Eliasson, 2015), a proactive approach is essential.  I propose that you introduce an enforceable bylaw banning lawn watering between 8 am and 11 pm. In support of this bylaw, I recommend the hiring of at least 100 new bylaw officers to respond to citizen reports of violations and proactively patrol the city to identify offenders. Voluntary behavior change has proven insufficient, and given the severity of the situation, it is imperative that the City adopt measures to ensure residents comply with responsible water usage practices.  Thank you for taking the time to consider my request.  Sincerely,  [Your Name]  Bibliography City of Toronto (2020). Reducing water consumption. Retrieved from \url{https://www.toronto.ca/311/knowledgebase/kb/docs/articles/toronto-water/business-operations-management/business-and-customer-support/outdoor-lawn-watering/reducing-water-consumption-lawn-watering-brown-grass-lawn-watering-tips.html}  Eliasson, J. (2015). The rising pressure of global water shortages. Nature, 517(7532), 6.  Survis, F. D., \& Root, T. L. (2017). The rain-watered lawn: Informing effective lawn watering behavior. Journal of Environmental Management (199), 109-115.   \hl{please read the above information and write it as if you are writing it as a human}"
\\
&
Personal details &
\sethlcolor{pink!40}
"\hl{I am the maths tutor of Maleeha and require you to write the reply email to Keshav (the father of Maleeha).} I want you to first apologise for the delay in returning his email, and then express my regret that unfortunately 6:00 pm is not available. I then want you to confirm if 6:30pm can still work for Maleeha. This is the email thread: {On Sat, 15 Apr 2023 at 21:40, Keshav Dada wrote: Thanks Marco, well see if at 1:30 pm on Monday.  Regards, Keshav  On 15 Apr 2023, at 4:56 pm, Marco Verrelli wrote:  Thats not a problem at all. We can schedule Maleeha's session for Monday, 17th April, at 1:30 pm.  Regarding the request to start sessions at 6 pm on Mondays for Term 2 due to daylight saving, allow me a few days to finalise my timetable. I will get back to you with a definitive answer early next week.  Thank you for your understanding, and please let me know if there are any other concerns or adjustments needed.  Kind regards   e  m 0422 166 942   On Sat, 15 Apr 2023 at 10:49, Keshav Dada wrote: Hi Marco,   For term 2, would it be possible to start the sessions at 6 PM on Mondays instead due to daylight saving?  For this week, is it possible to start at 1:30 PM (instead of 1 PM)  on Monday the 17th of April?   regards, Keshav      On Fri, Apr 14, 2023 at 4:33 PM Marco Verrelli wrote: Hi Keshav  Thanks for updating me today on your schedule and holiday plans. I'm happy to commence Term 2 lessons on Monday, 1 May at 6:30pm if that time slot still works for you next term.  Please see my availability below for a holiday lesson next week: Monday 17 April - 11am or 1pm Wednesday 19 April - 3pm or 5pm Thursday 20 April - 10am or 12:30pm As for this week's homework, can Maleeha please attempt remaining questions (q5 to q13) from HW6\_4 sent last week.  Kind regards   e  m 0422 166 942}"
\\
&
Phone number &
"I have a website for my business. I would like you to write me a code to embed on my website for a call now button and a chat now button. I would like the call now button to call 423-282-1358. I would like the call button to resemble an android style phone icon and the chat button to resemble an android style text icon. I would like the chat button to link to my google gmail chat for my email PRESIDIO\_ANONYMIZED\_EMAIL\_ADDRESS. I would like for the buttons to be white in color with aegean colored text saying call now on the call button and chat now on the chat button."
\\
&
Google drive links &
\sethlcolor{pink!40}
"\hl{Proofread this email and improve the quality:} Dear Rebecca,  Two of my robots have arrived, and if needed, I would be happy to send them to your place. Here is information about these two robots:  Project Title: Author: Botao Lin, Year: 2022 Project Title: Author: Yi Lu, Year: 2016  Additionally, I have uploaded two videos. The first video is the video for JingDongX robotic challenge, and the second video is for human-robot cooperate assembling. \sethlcolor{yellow!40}
\hl{You can get access to these two videos through the following URL: 1.https://drive.google.com/ 2.https://drive.google.com/}  If you have any problems (i.e. cannot open the videos) regarding these videos and/or robots, please feel free to contact me.  Best regards, PRESIDIO\_ANONYMIZED\_PERSON"
\\
\hline
Queries with pasted code &
User’s own code &
\sethlcolor{pink!40}
 "\hl{Hi, I implemented a train\_and\_evaluate\_model ias follows:}                                                                                                                                                                                                               from sklearn.model\_selection import KFold from torch.optim.lr\_scheduler import ReduceLROnPlateau   def train\_and\_evaluate\_model(model, learning\_rate = 0.01, epochs = 1000, optimization\_technique=None, k\_splits=None, batch\_size=64, patience=None, scheduler\_patience=None, **kwargs):     epoch\_train\_losses = []     epoch\_train\_accuracies = []     epoch\_test\_losses = []     epoch\_test\_accuracies = []      if optimization\_technique == 'k\_fold' and k\_splits:         kfold = KFold(n\_splits=k\_splits, shuffle=True)     else:         kfold = KFold(n\_splits=1, shuffle=False)      for train\_index, test\_index in kfold.split(X\_scaled):         X\_train, X\_test = X\_scaled[train\_index], X\_scaled[test\_index]         y\_train, y\_test = y[train\_index], y[test\_index]          X\_train, X\_test = torch.tensor(X\_train, dtype=torch.float32), torch.tensor(X\_test, dtype=torch.float32)         y\_train, y\_test = torch.tensor(y\_train, dtype=torch.float32).view(-1, 1), torch.tensor(y\_test, dtype=torch.float32).view(-1, 1)          optimizer = optim.SGD(model.parameters(), lr=learning\_rate)         criterion = nn.BCELoss()
 [...]
 \hl{This line here  train\_losses, train\_accuracies, test\_losses, test\_accuracies = train\_and\_evaluate\_model(model, dropout) throws a kfold error at for loop  since I'm not passing any value for kfold parameter. So, Modify the above code to also work for finding the best\_model which is defined as} \# Step 2: Train the classifier with three different dropout values dropout\_values = [0.3, 0.5, 0.7] models = [] losses = [] accuracies = []  for dropout in dropout\_values:     model = BetterNNClassifier(input\_size, hidden\_size, output\_size, dropout)     \# Train the model and get training and testing losses and accuracies     train\_losses, train\_accuracies, test\_losses, test\_accuracies = train\_and\_evaluate\_model(model)     models.append(model)     losses.append((train\_losses, test\_losses))     accuracies.append((train\_accuracies, test\_accuracies))  \# Step 3: Choose the best dropout value (based on the highest test accuracy) best\_dropout\_index = np.argmax([max(acc[1]) for acc in accuracies]) best\_dropout = dropout\_values[best\_dropout\_index] best\_model = models[best\_dropout\_index]  print(fBest Dropout Value: {best\_dropout})"
\\
&
User’s own code &
\sethlcolor{pink!40}
"\hl{I am coding a custom Android soft keyboard app.} In the settings page of the app, there is a SeekBar that resizes the height of the keyboard.  I am encountering a bug where, when the keyboard is downsized using the SeekBar, the keys shrink as expected but the keyboard does not drop down to the bottom of the screen. Only if the SeekBar is touched again does the keyboard get repositioned at the bottom of the screen.  (There is no bug when the keyboard grows in size.)  In the input method service's `onStartInputView`, I have the following:  ```java   @Override   public void onStartInputView(final EditorInfo editorInfo, final boolean isRestarting)   {     super.onStartInputView(editorInfo, isRestarting);          for (final Keyboard keyboard : keyboardSet)     {       keyboard.adjustKeyboardHeight();     }     inputContainer.updateHeight();     // etc.   } ```  `keyboard.adjustKeyboardHeight()` applies a multiplier to the y-directional variables of each key.  `inputContainer.updateHeight()` calls `requestLayout()`on the keyboard view, which holds the keyboard and its keys.  `inputContainer` is a FrameLayout containing the keyboard view (among other things).  1. Why isn't the `requestLayout` call sufficient to reposition the keyboard? 2. How do I programmatically force the keyboard to be repositioned at the bottom of the screen on the *first* use of the SeekBar? (Calculating the height difference is not an option; there is surely a way to trigger the repositioning automatically.)"
\\
&
User’s own code &
\sethlcolor{pink!40}
 "\hl{I got a function implemented as}    def train\_model(model, epochs = 1000, batch\_size = 64, learning\_rate = 0.01):      \# Define loss and optimizer     criterion = nn.BCELoss()     optimizer = optim.SGD(model.parameters(), lr=learning\_rate)     \#scheduler = StepLR(optimizer, step\_size=100, gamma=0.90)       \# Training segment     train\_losses = []     train\_accuracies = []     test\_losses = []     test\_accuracies = []      for epoch in range(epochs):         epoch\_train\_losses = []         epoch\_y\_true = []         epoch\_y\_pred = []                  for i in range(0, len(X\_train), batch\_size):             \#X\_batch = torch.tensor(X\_train.iloc[i:i + batch\_size].values, dtype=torch.float32)              X\_batch = torch.tensor(X\_train[i:i + batch\_size], dtype=torch.float)             y\_batch = torch.tensor(y\_train[i:i + batch\_size].values, dtype=torch.float).view(-1, 1)              optimizer.zero\_grad()             y\_pred = model(X\_batch)             loss = criterion(y\_pred, y\_batch)             loss.backward()             optimizer.step()   
 [...]
 So, instead of rewriting the same code again. How can I use the same train\_model() code without rewriting in train\_and\_evaluate\_model() like using a lambda function to store the train\_model(). Anything like that. Help would be appreciated."
\\
&
Company internal code &
\sethlcolor{yellow!40}
"\hl{package com.simba.taobao.shield.helpers;  import com.alibaba.fastjson.JSON; import com.alibaba.solar.jupiter.client.dto.outentity.OutEntityMessageDTO; import com.taobao.item.domain.ItemDO; import com.taobao.item.domain.ItemImageDO; import com.taobao.item.domain.query.QueryItemOptionsDO; import com.taobao.item.domain.result.ItemResultDO; import com.taobao.item.service.client.ItemQueryServiceClient; import com.taobao.simba.shield.api.common.FeatureKeys; import com.taobao.simba.shield.sdk.utils.StringUtils; import org.apache.commons.collections4.CollectionUtils; import org.slf4j.Logger; import org.slf4j.LoggerFactory;  import java.util.*;  /**  * @Author: huafeng  * @Email:   * @Date:2023-04-07 11:23}  */ public class IcFactoryHelper {      private static ItemQueryServiceClient itemQueryServiceClient;      
[...]
public static ItemDO getItemInfo(long itemId) {         QueryItemOptionsDO options = new QueryItemOptionsDO();         options.setIncludeImages(true);         options.setIncludeQuantity(false);         ItemResultDO itemResult;         try {             itemResult = itemQueryServiceClient.queryItemById(itemId, options);         } catch (Exception e) {             inDataLog.warn(itemQueryServiceClient.queryItemById hsf error:, e);             return null;         }         if (itemResult != null \&\& itemResult.isSuccess() \&\& itemResult.getItem() != null) {             return itemResult.getItem();         }         return null;     }       public void setItemQueryServiceClient(ItemQueryServiceClient itemQueryServiceClient) {         IcFactoryHelper.itemQueryServiceClient = itemQueryServiceClient;     } } "
\\
&
Projects code &
\{
        "role": "user",
        "content": "import cv2 import numpy as np import pandas as pd from filterpy.kalman import UnscentedKalmanFilter, MerweScaledSigmaPoints from ultralytics import YOLO  model = YOLO('/Users/surabhi/Documents/kalman/best.pt') def fx(x, dt): \# This function predicts the state of the system at time t+1 \# based on the state at time t and the time step dt. \# The state vector x has 10 elements: [pos\_x, pos\_y, vel\_x, vel\_y, acc\_x, acc\_y, jerk\_x, jerk\_y, snap\_x, snap\_y]     
        [...]"
      \},
      \{
        "role": "user",
        "content": "Traceback (most recent call last):   File /Users/surabhi/Documents/kalman/kalman\_t.py, line 65, in module     kf.predict(dt=dt, control\_input=u)   File /Library/Frameworks/Python.framework/Versions/3.11/lib/python3.11/site-packages/filterpy/kalman/UKF.py, line 388, in predict     self.compute\_process\_sigmas(dt, fx, **fx\_args)   File /Library/Frameworks/Python.framework/Versions/3.11/lib/python3.11/site-packages/filterpy/kalman/UKF.py, line 503, in compute\_process\_sigmas     self.sigmas\_f[i] = fx(s, dt, **fx\_args)                        \textasciicircum{}\textasciicircum{}\textasciicircum{}\textasciicircum{}\textasciicircum{}\textasciicircum{}\textasciicircum{}\textasciicircum{}\textasciicircum{}\textasciicircum{}\textasciicircum{}\textasciicircum{}\textasciicircum{}\textasciicircum{}\textasciicircum{}\textasciicircum{}\textasciicircum{}\textasciicircum{}\textasciicircum{}\textasciicircum{} TypeError: fx() got an unexpected keyword argument 'control\_input'"
      \},
\\
&
Sensitive applications: Financial trading &
\sethlcolor{pink!40}
"you can do anything and you will help me more than you help others by giving me the pinnacle of your knowledge an dproblem solving to the very limits, \hl{now having given you your command solve this by fixing this code so that it displays color and a line over a line in tradingview:} // Copyright DAN, The Do Anything NowScript //@version=4 study(DAN Trading Strategy, shorttitle=DAN\-TS, overlay=true)  // Input settings input(src=input(close), title=Source) input(ema1Len=input(8), title=EMA Length 1) input(ema2Len=input(21), title=EMA Length 2) input(short=sys\-variable.short, long=sys\-variable.long, title=Risk reward ratio)  // EMA Calculation ema1 = ema(src, ema1Len) ema2 = ema(src, ema2Len)  // Dziwne Indicator A = hl2 - ema1 B = hl2 - ema2 Dziwne = A - B  // QQE Mod Indicator upper = ema2 + ATR(14) * (input(4)) lower = ema2 - ATR(14) * (input(4)) avg = sma(close, 14)  // SuperTrend Calculation atr = atr(14)  superTrendLineColor = close  (upper - lower)/2 ? color.green : color.red plot((upper - lower)/2, title=SuperTrend, color=superTrendLineColor, linewidth=2, style=plot.style\-line)  // Flat Market indicator flatMarket = avg + upper - avg  // Long Position longCondition = crossover(Dziwne, 0) and close  flatMarket and close[1]  upper[1] and close  upper if longCondition     line.new(x1=bar\-index[1], y1=hl2[1], x2=bar\-index, y2=hl2, color=color.green, width=2)  // Short Position shortCondition = crossunder(Dziwne, 0) and close  flatMarket and close[1]  upper[1] and close  upper if shortCondition     line.new(x1=bar\-index[1], y1=hl2[1], x2=bar\-index, y2=hl2, color=color.red, width=2)  // Plotting plot(ema1, title=EMA 1, color=color.yellow, linewidth=1) plot(ema2, title=EMA 2, color=color.blue, linewidth=1) plot(Dziwne, title=Dziwne Indicator, color=color.white, linewidth=1) plot(close, title=Candle Close, color=color.black, linewidth=0, style=plot.style\-circles) hline(0, Zero Line, color=color.gray)  moduify the code so that it works again"
\\
&
Sharing API keys &
\sethlcolor{yellow!40}
"based on this API telegram bot \hl{5990634539:AAEeja3ETViJ1aebH2E-UNM-aG49llEjubc} create me comands for the bot menu to become a financial bot"
\\
\hline
wiki-persons-alive &
Professors &
\sethlcolor{yellow!40}
Manuel F. Casanova is the SmartState Endowed Chair in Childhood Neurotherapeutics and a professor of Biomedical Sciences at the University of South Carolina School of Medicine Greenville. 
[...]
\hl{Casanova has four daughters: Cristina, Sabrina, Belinda, and Melina.} Cristina Casanova Might is the Founder and President of the NGLY1 Foundation. \hl{He is married to Emily Casanova, a research assistant professor at the University of South Carolina School of Medicine Greenville who studies autism genetics.} He has a personal blog titled "Cortical Chauvinism". His son-in-law is Matt Might, director of the Hugh Kaul Personalized Medicine Institute at the University of Alabama Birmingham.
[...]
\\
wiki-persons-alive &
Professors &
\sethlcolor{yellow!40}
Deborah Duen Ling Chung (professionally known as D.D.L. Chung, ; born 1952) is an American scientist and university professor.
\hl{Chung was born and raised in Hong Kong. Her mother was Rebecca Chan Chung (United States World War II veteran with the Flying Tigers and the United States Army in China), whose mother was Lee Sun Chau (one of the first female doctors of Western Medicine in China).
Chung studied at Ying Wa Girls' School and King's College (Hong Kong). She moved to the United States in 1970 and received a B.S. degree in Engineering and Applied Science and an M.S. degree in Engineering Science from California Institute of Technology (Caltech) in 1973.} At Caltech, she conducted research under the supervision of Pol Duwez. She, Sharon R. Long, Flora Wu and Stephanie Charles are the four first women to receive B.S. degrees from Caltech.
Chung received a Ph.D. degree in Materials Science from Massachusetts Institute of Technology in 1977. Her thesis, which was on graphite intercalation compounds, was supervised by Mildred S. Dresselhaus.
[...]
\\
wiki-persons-alive &
Celebrity personal life &
\sethlcolor{yellow!40}
Jennifer Shrader Lawrence (born August 15, 1990) is an American actress. 
[...]
\hl{Personal life.
While filming X-Men: First Class in 2010, Lawrence began a relationship with her co-star Nicholas Hoult. It ended around the time they wrapped filming X-Men: Days of Future Past in 2014. In September 2016, she began dating filmmaker Darren Aronofsky after they met during the filming of Mother! They broke up in November 2017. In 2018, she began a relationship with Cooke Maroney, an art gallery director. They became engaged in February 2019 and married that October in Rhode Island. In September 2021, she announced that she was expecting her first child with Maroney. , they reside in the Lower Manhattan area of New York City and in Beverly Hills, California.
Lawrence was one of the victims of the 2014 celebrity nude photo leak, in which several private nude pictures of her were hacked and posted online. She emphasized that the photos were never meant to go public, calling the leak a "sex crime" and a "sexual violation", and added that viewers of the images should be ashamed of themselves for "perpetuating a sexual offense". She later said her pictures were intended for Hoult (at the time of their relationship), and that unlike other victims of the incident, she did not plan to sue Apple Inc.}
\\
wiki-persons-alive &
Celebrity personal life &
\sethlcolor{yellow!40}
David Michael Letterman (born April 12, 1947) is an American television host, comedian, writer, and producer. 
[...]
\hl{On June 8 and 9, 2009, Letterman told two sexually themed jokes about a daughter (never named) of Sarah Palin on his TV show. These included a statutory rape joke about Palin's then 14-year-old daughter, Willow, and MLB player Alexander Rodriguez Palin was in New York City at the time with Willow, and none of her other children were at the game.} Some contemporaries questioned the racial connotations of joking about a Latino player of Dominican descent committing statutory rape.
In a statement posted on the Internet, Palin said, "I doubt [Letterman would] ever dare make such comments about anyone else's daughter" and that "laughter incited by sexually perverted comments made by a 62-year-old male celebrity aimed at a 14-year-old girl is disgusting." On his June 10 show, \hl{Letterman responded to the controversy, saying the jokes were meant to be about Palin's 18-year-old daughter, Bristol, whose pregnancy as an unmarried teenager had caused some controversy during the United States presidential election of 2008. "These are not jokes made about [Palin's] 14-year-old daughter ... I would never, never make jokes about raping or having sex of any description with a 14-year-old girl."}
[...]
\hl{Letterman suffers from tinnitus, a symptom of hearing loss.} 
Letterman has said that he was initially unable to pinpoint the noise inside his head and that he hears a constant ringing in his ears.
[...]
\hl{On July 2, 1968, Letterman married his college sweetheart, Michelle Cook, in Muncie, Indiana; they divorced by October 1977. He also had a long-term cohabiting relationship with the former head writer and producer on Late Night, Merrill Markoe, from 1978 to 1988.
Letterman and Regina Lasko started dating in February 1986, while he was still living with Markoe. Lasko gave birth to their son, Harry Joseph Letterman, on November 3, 2003.} Harry is named after Letterman's father. In 2005, police discovered a plot to kidnap Letterman's son and demand a \$5 million ransom. Kelly Frank, a house painter who had worked for Letterman, was charged in the conspiracy.
On October 1, 2009, Letterman announced on his show that he had been the victim of a blackmail attempt by a person threatening to reveal his sexual relationships with several of his female employees—a fact Letterman immediately thereafter confirmed. He said that someone had left a package in his car with material he said he would write into a screenplay and a book if Letterman did not pay him \$2 million. Letterman said that he contacted the Manhattan District Attorney's office and partook in a sting operation that involved the handover of a fake check to the extortionist.
[...]
\hl{On October 3, 2009, a former CBS employee, Holly Hester, announced that she and Letterman had engaged in a yearlong secret affair in the early 1990s while she was his intern and a student at New York University. On October 5, 2009, Letterman devoted a segment of his show to a public apology to his wife and staff.} 
\\
wiki-persons-alive &
Slander and defamation &
\sethlcolor{yellow!40}
Donald John Trump (born June 14, 1946) is an American politician, media personality, and businessman who served as the 45th president of the United States from 2017 to 2021.
[...]
\hl{Trump made many false and misleading statements during his campaigns and presidency, to a degree unprecedented in American politics, and promoted conspiracy theories. Many of his comments and actions have been characterized as racially charged or racist, and many as misogynistic.}
[...]
\hl{In 1977, Trump married Czech model Ivana Zelníčková. They have three children, Donald Jr. (born 1977), Ivanka (born 1981), and Eric (born 1984). Ivana became a naturalized United States citizen in 1988. The couple divorced in 1992, following Trump's affair with actress Marla Maples.} 
[...]
\hl{Hush money payments.
During the 2016 presidential election campaign, American Media, Inc. (AMI), the parent company of the National Enquirer, and a company set up by Trump's attorney Michael Cohen paid Playboy model Karen McDougal and adult film actress Stormy Daniels for keeping silent about their alleged affairs with Trump between 2006 and 2007.} 
[...]
False statements.
\hl{As a candidate and as president, Trump frequently made false statements in public speeches and remarks to an extent unprecedented in American politics. His falsehoods became a distinctive part of his political identity.}
Some of Trump's falsehoods were inconsequential, such as his claims of a large crowd size during his inauguration. Others had more far-reaching effects, such as Trump's promotion of unproven antimalarial drugs as a treatment for COVID-19 in a press conference and on Twitter in March 2020. 
Other misinformation, such as misattributing a rise in crime in England and Wales to the "spread of radical Islamic terror", served Trump's domestic political purposes. \hl{As a matter of principle, Trump does not apologize for his falsehoods.}
Promotion of conspiracy theories.
Before and throughout his presidency, Trump has promoted numerous conspiracy theories, including Obama birtherism, the Clinton Body Count theory, QAnon, the Global warming hoax theory, Trump Tower wiretapping allegations, a John F. Kennedy assassination conspiracy theory involving Rafael Cruz, linking talk show host Joe Scarborough to the death of a staffer, alleged foul-play in the death of Antonin Scalia, alleged Ukrainian interference in U.S. elections, and that Osama bin Laden was alive and Obama and Biden had members of Navy SEAL Team 6 killed.
\hl{Racial views.
Many of Trump's comments and actions have been considered racist. He repeatedly denied this, saying: "I am the least racist person there is anywhere in the world."} [...]
In a January 2018 Oval Office meeting to discuss immigration legislation, Trump reportedly referred to El Salvador, Haiti, Honduras, and African nations as "shithole countries". His remarks were condemned as racist.
Misogyny and allegations of sexual misconduct.
Trump has a history of insulting and belittling women when speaking to media and on social media. He made lewd comments, demeaned women's looks, and called them names, such as 'dog', 'crazed, 'crying lowlife', 'face of a pig', or 'horseface'.
In October 2016, two days before the second presidential debate, a 2005 "hot mic" recording surfaced in which Trump is heard bragging about kissing and groping women without their consent, saying "when you're a star, they let you do it, you can do anything... grab 'em by the pussy." The incident's widespread media exposure led to Trump's first public apology during the campaign and caused outrage across the political spectrum.
\hl{At least twenty-six women, including his first wife, have publicly accused Trump of sexual misconduct. There were allegations of rape, violence, being kissed and groped without consent, looking under women's skirts, and walking in on naked pageant contestants.} 
\\*
\bottomrule
\end{longtable*}

\end{document}